\documentclass[10pt,twocolumn,letterpaper]{article}

\usepackage[pagenumbers]{cvpr} %

\usepackage{tabularx,multirow,adjustbox,colortbl}

\definecolor{cvprblue}{rgb}{0.21,0.49,0.74}
\usepackage[breaklinks,colorlinks,allcolors=cvprblue]{hyperref}

\def\confName{CVPR}
\def\confYear{2027}

\title{Consistency-Aware Text-Driven Representation Learning for Multimodal Vehicle Re-Identification}
\author{%
  \parbox[t]{0.94\textwidth}{%
    \centering\normalfont
    \textbf{%
      Tong~Ding\textsuperscript{1},
      Yuan~Sun\textsuperscript{2},
      Xu~Wang\textsuperscript{3},
      Yongxiang~Li\textsuperscript{4},
      Xingfeng~Li\textsuperscript{5},
      Chao~Su\textsuperscript{3,*}%
    }\\[4pt]
    {\small
      \textsuperscript{1}School of Software, Sichuan University\\
      \textsuperscript{2}National Key Laboratory of Fundamental Algorithms and
      Models for Engineering Simulation, Sichuan University\\
      \textsuperscript{3}School of Computer Science, Sichuan University\\
      \textsuperscript{4}School of Computing and Artificial Intelligence,
      Southwest Jiaotong University\\
      \textsuperscript{5}School of Computer Science and Technology,
      Southwest University of Science and Technology
    }%
  }%
}

\begin{document}
\maketitle

\AddToShipoutPicture*{%
  \AtTextLowerLeft{%
    \put(0,-6){\rule{0.4\columnwidth}{0.4pt}}%
    \put(0,-16){\normalfont\footnotesize
      \textsuperscript{*}Corresponding author.}%
  }%
}

\begin{abstract}
Multimodal vehicle re-Identification (ReID) aims to retrieve the same vehicle by utilizing complementary information across heterogeneous modalities. Recent studies generate vehicle descriptions for images in each modality, using them as semantic references to guide models to focus on corresponding visual cues or using them to supply identity information. However, existing generation pipelines often emphasize descriptive completeness while overlooking the requirements for using text as a semantic reference and for identity supplementation. Moreover, prior methods provide limited control over how textual semantics guide visual feature formation during encoding, and lack selective supplementation for each modality based on complementary identity cues retained by other modalities. To address these issues, we propose CTRL, a Consistency-Aware Text-Driven Representation Learning framework. Its text generation pipeline unifies attribute values and models modality-specific visibility to generate descriptions supported by the corresponding images and consistent in attribute values across modalities. Intra-modal Text-guided Feature Refinement (ITFR) uses text to assess the identity relevance of image regions and thereby constrains the scope of information propagation during visual encoding, suppressing interference from weak-identity information. Cross-modal Text-guided Semantic Completion (CTSC) assesses textual identity semantics based on the degree of source-modality support and the strength of target-modality responses, selecting reliable complementary cues for cross-modal identity supplementation. Experiments on three multimodal vehicle ReID datasets show the method's superior effectiveness.
\end{abstract}

\section{Introduction}

Vehicle re-identification~\cite{DRDL,GS-TRE,VERI-Wild,EALN,VANet,HRCN} aims to retrieve the same vehicle images from a gallery captured across different camera views. Traditional methods~\cite{TAMR,PAMTRI,PVEN,GiT} rely primarily on RGB images and lack robustness to variations in illumination, weather, and occlusion. Multimodal vehicle re-identification~\cite{HAMNet,CCNet,FACENet} combines RGB, near-infrared (NIR), and thermal infrared (TIR) images to exploit complementary information from different imaging mechanisms and learn more complete, robust vehicle identity representations in complex environments. Existing studies~\cite{IDEA,NEXT,CCL} show that combining multimodal vehicle ReID with vision-language learning can substantially improve model performance. Given the lack of textual annotations for images and the high cost of manual annotation, MLLM-based text generation pipelines~\cite{TVILFM,CLIPSCGI} have received increasing attention.

\begin{figure}[t]
  \centering
  \includegraphics[width=\columnwidth]{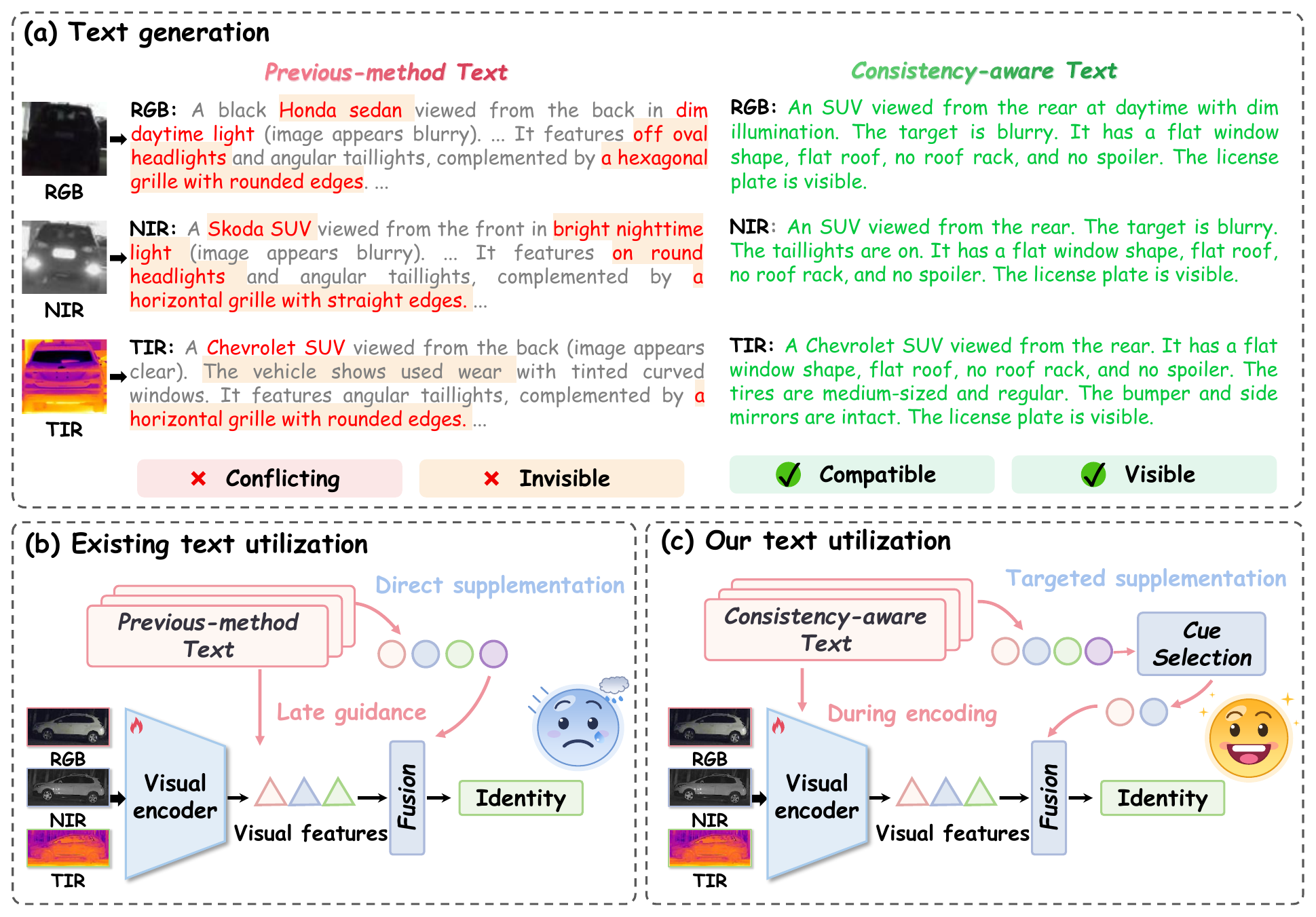}
  \vspace{-14pt}
  \caption{Motivation of CTRL. (a) Red text indicates conflicting descriptions of the same vehicle across modalities, orange shading marks visually unsupported content, and green text denotes consistent, visually grounded descriptions. (b) Limitations of existing text utilization. (c) Our proposed approach to text utilization.}
  \label{fig:motivation}
  \vspace{-14pt}
\end{figure}

Text generally serves two non-exclusive roles in existing methods, namely serving as a semantic reference to guide models to focus on corresponding visual cues and supplying identity information to visual features. To effectively serve both roles, generated descriptions should satisfy two consistency requirements. The former requires intra-modal image-text consistency, with each description supported by its corresponding image; otherwise, it may guide the model toward visual evidence absent from that image. The latter requires cross-modal attribute-value consistency. Modality descriptions can be complementary, but must agree on shared identity attributes to avoid conflicting information. However, as illustrated in Figure~\ref{fig:motivation}, existing generation pipelines~\cite{TVILFM,NEXT} emphasize descriptive completeness without explicitly enforcing both consistency requirements above. Furthermore, existing methods exhibit limitations in text utilization. When text serves as a semantic reference, existing methods lack effective mechanisms to use text to regulate information propagation during visual encoding, restricting its influence on visual feature formation. When text is used for identity supplementation, modality descriptions can reveal complementary cues across imaging mechanisms, but inadequate consideration of the degree of source-modality support and the strength of target-modality responses may hinder the selection of reliable complementary cues, limiting effective cross-modal identity supplementation.

To address these issues, we propose CTRL, a Consistency-Aware Text-Driven Representation Learning framework for multimodal vehicle ReID. It comprises a consistency-aware text-generation pipeline and two collaborative modules, namely, Intra-modal Text-guided Feature Refinement (ITFR) and Cross-modal Text-guided Semantic Completion (CTSC). The pipeline processes images of the same vehicle from all three modalities with MLLMs to generate candidate attribute values and modality-specific visibility judgments with ordinal confidence levels. It then aggregates these outputs to unify attribute values across modalities and constructs each modality description according to attribute visibility. ITFR uses visual features and corresponding descriptions to assess the identity relevance of image regions and select identity-discriminative regions. During visual encoding, it applies an attention mask so that the global feature and the selected regional features attend only to one another, suppressing interference from weak-identity information and enhancing the identity discriminability of visual features. CTSC extracts candidate identity semantics from the descriptions of other modalities. It assesses their reliability using source-modality visual features and their redundancy using target-modality visual and textual features, selecting reliable complementary cues and incorporating them into the target representation. Our main contributions are as follows:

\begin{itemize}
\item To generate descriptions satisfying intra-modal image-text and cross-modal attribute-value consistency, we propose a text generation pipeline that leverages ordinal confidence levels and modality-specific visibility to harness MLLMs in producing reliable textual descriptions.

\item We propose CTRL, a consistency-aware text-driven representation learning framework with ITFR and CTSC. ITFR constrains information propagation during visual encoding to suppress interference, while CTSC considers the degree of source-modality support and the strength of target-modality responses to select reliable complementary cues for cross-modal identity supplementation.

\item Extensive experiments on three benchmarks show our method's superior effectiveness.
\end{itemize}

\begin{figure*}[t]
  \centering
  \includegraphics[width=0.85\textwidth]{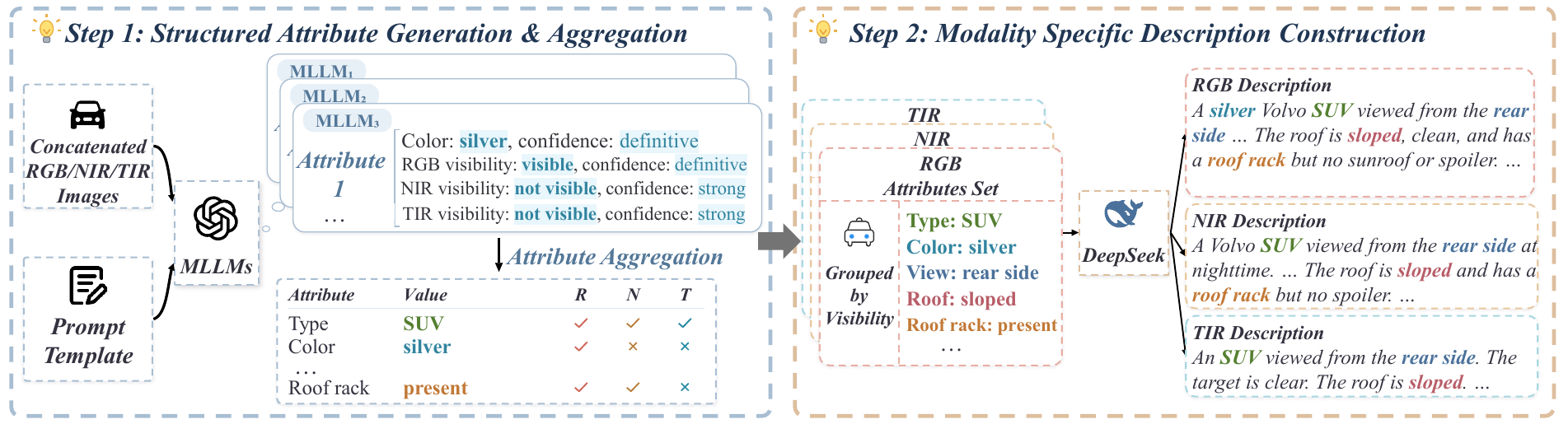}
\vspace{-4pt}
  \caption{Our consistency-aware text generation pipeline. Multiple MLLMs jointly process the RGB, NIR, and TIR images to generate confidence-aware attribute candidates, aggregate unified attribute values and modality visibility, and construct consistency-aware, modality-specific descriptions using visibility-based selection.}
  \label{fig:pipeline}
\vspace{-12pt}
\end{figure*}

\section{Related Work}

\subsection{Vision-Language Learning in Re-Identification}

Large-scale vision-language foundation models such as CLIP~\cite{CLIP} possess rich visual-semantic knowledge. Building on this, CLIP-ReID~\cite{CLIPReID} pioneered the adaptation of CLIP to ReID and used identity-specific learnable text prompts to constrain visual representations. PromptSG~\cite{PromptSG} further maps images into pseudo-tokens and inserts them into text templates; neither method produces readable instance-level descriptions. Subsequently, CLIP-SCGI~\cite{CLIPSCGI} and TVI-LFM~\cite{TVILFM} use MLLMs to generate image descriptions, though free-form outputs can be redundant and structurally inconsistent. IDEA~\cite{IDEA} generates structured attribute descriptions using spectrum-specific prompts and key attribute extraction. NEXT~\cite{NEXT} further improves description completeness through attribute confidence and cross-modal completion. However, existing text generation methods do not explicitly enforce both intra-modal image-text consistency and cross-modal attribute-value consistency. Consequently, even more complete descriptions may still have limited applicability to Multimodal Vehicle ReID.

\subsection{Multimodal Vehicle Re-Identification}

Multimodal vehicle ReID exploits complementary multispectral information to improve retrieval reliability in complex environments. HAMNet~\cite{HAMNet} pioneered multispectral vehicle ReID through adaptive fusion. GPFNet~\cite{GPFNet} uses graph structures to model modality relationships and progressively fuse cross-modal information. IDEA~\cite{IDEA} maps modality-specific textual semantics into pseudo-image tokens and inserts them into corresponding visual branches, thereby incorporating textual identity information into visual representations. NEXT~\cite{NEXT} uses text to guide semantic feature sampling. CCL~\cite{CCL} adaptively refines visual representations with text semantics according to estimated image-text correspondence difficulty. Despite these advances, existing methods provide limited control over how textual semantics regulate layer-wise information propagation during visual encoding. When text is used for identity supplementation, inadequate consideration of the degree of source-modality support and the strength of target-modality responses may hinder the effective selection of reliable complementary cues.

\section{Method}

\subsection{Consistency-Aware Text Generation Pipeline}

Most existing MLLM-based text generation pipelines~\cite{IDEA,TVILFM} for multimodal ReID take a single-modality image as input and generate a description for each modality separately. To improve descriptive completeness, some pipelines~\cite{NEXT} further use high-confidence attributes from other modalities to fill in missing information. Although this strategy enriches the descriptions, determining attribute values independently for each modality can cause cross-modal conflicts, and direct supplementation may introduce attributes that are not visible in the target image. To address these issues, as shown in Figure~\ref{fig:pipeline}, we jointly input RGB, NIR, and TIR images of the same vehicle into multiple MLLMs. For each predefined attribute, each MLLM outputs a candidate value and its confidence level, together with visibility judgments for that value in the RGB, NIR, and TIR images and the confidence level of each judgment.

\begin{figure*}[t]
  \centering
  \includegraphics[width=0.95\textwidth]{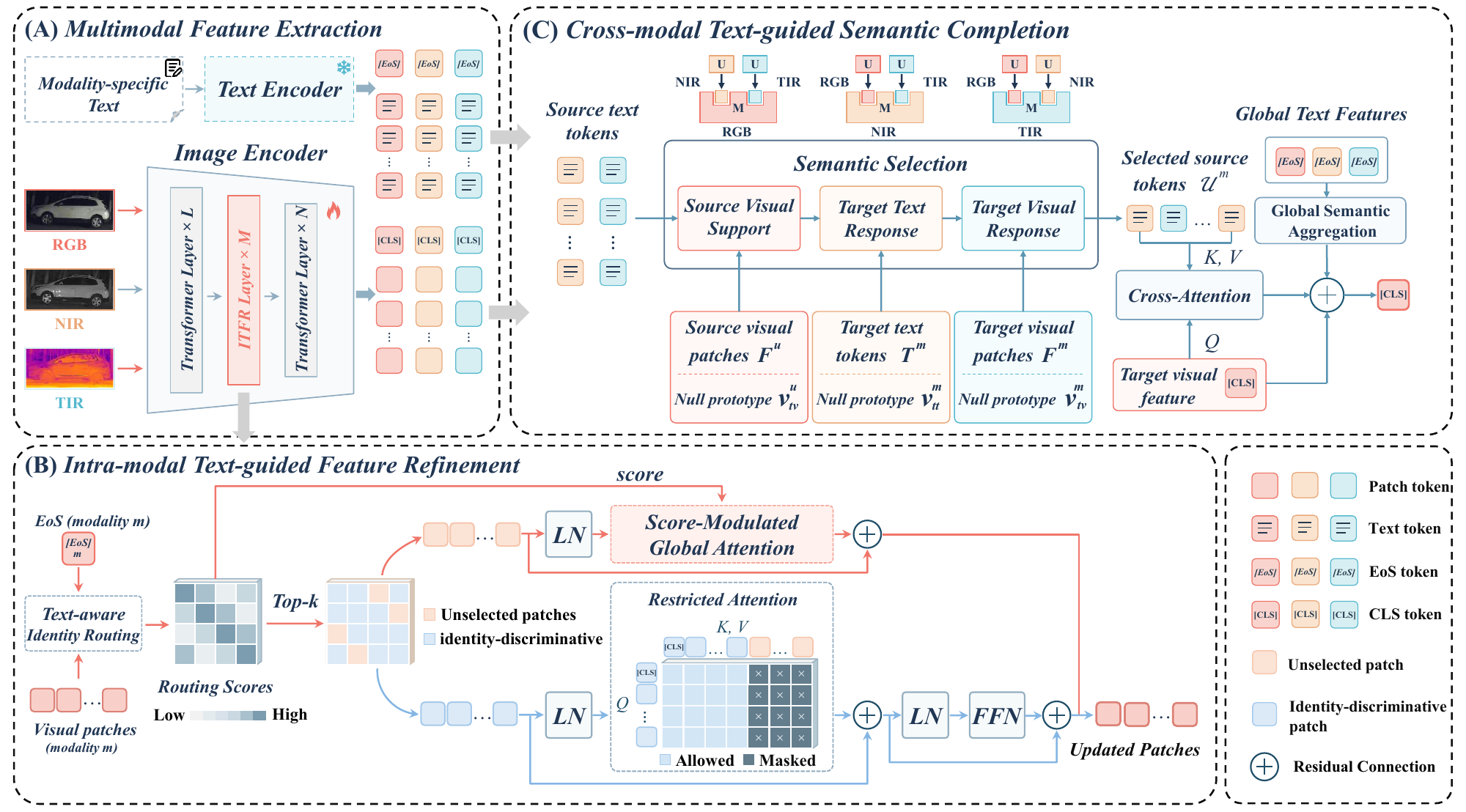}
    \vspace{-6pt}
  \caption{Overview of CTRL. (A) Multimodal feature extraction with a frozen text encoder and an image encoder equipped with ITFR layers. (B) Intra-modal Text-guided Feature Refinement. (C) Cross-modal Text-guided Semantic Completion.}
  \label{fig:framework}
\vspace{-12pt}
\end{figure*}

Based on these outputs, we aggregate candidate values by their confidence levels to determine a unified value for each attribute across the three modalities. We then retain only the outputs supporting the selected value and aggregate their modality-specific visibility judgments. Using the resulting visibility estimates, we select attributes judged to be verifiable from each modality image from the unified attribute set, forming three modality-specific subsets that are subsequently converted into textual descriptions. Since all subsets inherit their attribute values from the same unified set, shared attributes remain consistent across modality descriptions. Meanwhile, visibility-based selection restricts each description to information judged to be verifiable from its corresponding image.

\subsection{Intra-modal Text-guided Feature Refinement}

Existing methods~\cite{IDEA,NEXT,CCL} provide limited control over how textual semantics regulate layer-wise information propagation during visual encoding. During visual encoding, image patches and the CLS token exchange information through self-attention. Interference from weak-identity regions, such as the background and occluded regions, may also propagate, reducing the identity discriminability of visual features. To address this issue, as shown in Figure~\ref{fig:framework}, we propose Intra-modal Text-guided Feature Refinement (ITFR). We describe the module in detail below.

\textbf{Text-aware Identity Routing.} For simplicity, we omit the modality index in this subsection. When ITFR is enabled at the $l$-th Transformer layer of the CLIP visual encoder, let $F^{l}=[f_1^{l},\ldots,f_{N_v}^{l}]\in\mathbb R^{N_v\times D}$ denote the input sequence of patch features and $f_{\mathrm{cls}}^{l}$ the CLS token feature. Together, they form the complete visual sequence $[f_{\mathrm{cls}}^{l};F^{l}]$, where $f_i^{l}$ is the feature of the $i$-th image patch, and $N_v$ and $D$ denote the number of image patches and the feature dimension, respectively. We encode the text description of the corresponding image using the frozen CLIP text encoder and linearly project its EoS feature into the visual space, yielding $\hat t_{\mathrm{eos}}$. For each patch, we compute a visual score $p_i^l$ and a text score $q_i^l$ as follows:
\begin{equation}
p_i^{l}=\phi_v(f_i^{l}),\qquad
q_i^{l}=\cos\!\left(f_i^{l},\hat t_{\mathrm{eos}}\right).
\label{eq:itfr-scoring}
\end{equation}
The visual score reflects the patch's identity evidence, while the text score measures how closely its feature matches the corresponding description. We use both scores to compute the patch's identity routing score $r_i^l$:
\begin{equation}
r_i^{l}=\sigma\!\left(\operatorname{Norm}_i\!\left[p_i^{l}+\phi_r([p_i^{l};q_i^{l}])\right]\right).
\label{eq:itfr-routing}
\end{equation}
Here, $\phi_v$ and $\phi_r$ are independent multilayer perceptrons. The notation $[\cdot;\cdot]$ denotes feature concatenation, $\operatorname{Norm}_i$ standardizes scores across patches within each sample, and $\sigma$ denotes the sigmoid function.

A higher routing score suggests that a patch may be more relevant to vehicle identity. Given a retention ratio $\kappa$, we select the $\lfloor\kappa N_v+1/2\rfloor$ patches with the highest routing scores as identity-discriminative patches and denote their index set by $\Omega^{l}$. These patch features and the CLS token feature form the identity-discriminative set $A^{l}$:
\begin{equation}
A^{l}=\{f_{\mathrm{cls}}^{l}\}
\cup\{f_i^{l}\mid i\in\Omega^{l}\}.
\label{eq:itfr-set}
\end{equation}
\textbf{Identity-aware Feature Refinement.} To suppress interference from weak-identity regions during visual encoding, we apply an attention mask so that tokens in $A^l$ attend only to tokens within the set. Let $Q_A^l$ denote the queries of tokens in $A^l$, and $K^l,V^l$ the keys and values of the complete visual sequence $[f_{\mathrm{cls}}^l;F^l]$. They are obtained by applying layer normalization and linear projections to the corresponding features. For query $i$ in $A^l$ and key $j$ in the full visual sequence, we define the mask entry $M_{ij}^l$ as follows:
\begin{equation}
M_{ij}^{l}=
\begin{cases}
0, & f_j^{l}\in A^{l},\\
-\infty, & f_j^{l}\notin A^{l}.
\end{cases}
\label{eq:itfr-mask}
\end{equation}
Each row of the mask corresponds to a query within the set, and each column corresponds to a token in the complete visual sequence, including CLS. Applying this mask yields the attention aggregation result:
\begin{equation}
H_A^{l}=
\operatorname{softmax}\!\left(
\frac{Q_A^{l}(K^{l})^\top}{\sqrt d}+M^{l}
\right)V^{l}.
\label{eq:itfr-selected-attention}
\end{equation}
Here, $d$ is the query and key dimension, and the aggregated output is then used in a standard Transformer feature update. Attention scores for unselected patches are set to $-\infty$, yielding zero weights after normalization. This restricts attention interactions to within $A^l$, thereby suppressing interference from weak-identity regions.

Moreover, visual features are refined layer by layer during encoding, so some patches may remain unselected because their identity cues are insufficiently represented at the current layer. To allow these regions to undergo further refinement, we retain their original global attention and modulate the standard attention weights using routing scores to aggregate global context with less interference. For $f_i^l\notin A^l$, the aggregated output is
\begin{equation}
H_i^l=
\left[
\operatorname{softmax}\!\left(
\frac{Q_i^l(K^l)^\top}{\sqrt d}
\right)\odot s^l
\right]V^l.
\label{eq:itfr-global-attention}
\end{equation}
Here, $Q_i^l$ is the query derived from the feature $f_i^l$ of an unselected patch, $K^l,V^l$ are still obtained from the complete visual sequence, $s^l=[1,r_1^l,\ldots,r_{N_v}^l]$ is the routing score vector, and $\odot$ denotes element-wise multiplication. The aggregated output $H_i^l$ is projected and scaled by $r_i^l$ to form a residual update, which is added to the corresponding patch feature $f_i^l$. 

ITFR uses the estimated identity relevance of patches to constrain information propagation during visual encoding, suppressing interference from weak-identity information and thereby enhancing the identity discriminability of visual features.

\subsection{Cross-modal Text-guided Semantic Completion}

Although ITFR suppresses intra-modal interference, it operates within each modality's visual encoding and cannot incorporate identity cues more effectively captured by other modalities. When descriptions from other modalities are used for identity supplementation, inadequate consideration of the degree of source-modality support and the strength of target-modality responses hinders the effective selection of reliable complementary cues. To address this issue, we propose Cross-modal Text-guided Semantic Completion (CTSC). Its design is detailed below.

\textbf{Global Semantic Aggregation.} For an input image of modality $m\in\{R,N,T\}$, let $F^m=[f_1^m,\ldots,f_{N_v}^m]$ denote its sequence of patch features and $T^m=[t_1^m,\ldots,t_{N_t^m}^m]$ the content token feature sequence of its corresponding description, where $N_t^m$ is the number of content tokens in that description. We use $f_{\mathrm{cls}}^m$ and $t_{\mathrm{eos}}^m$ to denote the global visual feature and the EoS text feature, respectively. To use overall identity information at the description level, we fuse the EoS features of the three modalities:

\begin{equation}
t_{\mathrm g}
=\psi_g\!\left(
[t_{\mathrm{eos}}^R;t_{\mathrm{eos}}^N;t_{\mathrm{eos}}^T]
\right).
\label{eq:ctsc-global-semantics}
\end{equation}

Here, $\psi_g$ is a linear mapping. We compute the cosine similarity between the global visual feature $f_{\mathrm{cls}}^m$ and the corresponding EoS text feature $t_{\mathrm{eos}}^m$, and set negative values to zero to obtain the image-text relevance $\alpha^m$. After rescaling the norm of the fused semantics to match the scale of the target visual feature, we obtain

\begin{equation}
\bar f_{\mathrm{cls}}^m
=f_{\mathrm{cls}}^m+
\lambda\alpha^m
\frac{\|f_{\mathrm{cls}}^m\|_2}{\|t_{\mathrm g}\|_2}\,t_{\mathrm g}.
\label{eq:ctsc-global-update}
\end{equation}
$\lambda$ controls the strength of global semantic supplementation. While global aggregation captures the overall semantics of the descriptions, it yields a coarse-grained semantic representation. Moreover, individual content tokens may convey semantics that lack source-modality support or overlap with information already captured by the target modality. We therefore filter content tokens to obtain finer-grained, reliable complementary semantic information.

\textbf{Selection of Reliable Complementary Semantics.} For target modality $m$, content tokens from the descriptions of the other modalities $u\in\{R,N,T\}\setminus\{m\}$ provide candidate identity semantics. We assess the reliability and complementarity of these cues by examining their visual support in the source modality and the strength of their visual and textual responses in the target modality, respectively.

To unify these assessments, let $z$ denote a source text content token feature and $Z$ the reference sequence, which can be the source visual sequence $F^u$, the target text sequence $T^m$, or the target visual sequence $F^m$. Let $h\in\{tt,tv\}$ denote text-text and text-visual matching, respectively. The similarity between a candidate feature and a reference feature $y\in Z$ is

\begin{equation}
\operatorname{sim}_h(z,y)=
\cos\!\left(\psi_{h,Q}(z),\psi_{h,K}(y)\right).
\label{eq:ctsc-similarity}
\end{equation}

The linear mappings $\psi_{h,Q}$ and $\psi_{h,K}$ project the candidate and reference features into the same matching space. Since support for candidate semantics may be concentrated at a few reference positions, we compute the reference-match score $a_h(z,Z)$ by aggregating the similarities with a smooth maximum and normalizing by sequence length to reduce the effect of the number of reference tokens.

\begin{equation}
a_h(z,Z)=
\tau_h\log\!\left[
\frac{1}{|Z|}
\sum_{y\in Z}
\exp\!\left(
\frac{\operatorname{sim}_h(z,y)}{\tau_h}
\right)
\right],
\label{eq:ctsc-match}
\end{equation}

where $\tau_h>0$ is the aggregation temperature, and $|Z|$ is the number of valid tokens in the reference sequence.

To distinguish supported candidate semantics from those with insufficient support, we introduce a randomly initialized, learnable null prototype $\nu_h^v$ for each matching type $h$ and reference modality $v$. This prototype serves as a matching reference for the insufficient-support state. We denote the null-match score $b_h(z,v)$ between the candidate feature $z$ and the prototype by:

\begin{equation}
b_h(z,v)=
\cos\!\left(\psi_{h,Q}(z),\nu_h^v\right).
\label{eq:ctsc-null-match}
\end{equation}

$v$ denotes the modality of the reference sequence $Z$. We compare the reference-match score $a_h(z,Z)$ and the null-match score $b_h(z,v)$ to determine whether $Z$ supports the candidate semantics and denote the result by the binary support indicator $d_h(z,Z,v)\in\{0,1\}$.

\begin{equation}
d_h(z,Z,v)=
\left[
\operatorname{GS}_{\mathrm{hard}}\!\left(
\frac{[a_h(z,Z);b_h(z,v)]}{\gamma_h}
\right)
\right]_1.
\label{eq:ctsc-support}
\end{equation}

Here, $\operatorname{GS}_{\mathrm{hard}}$ denotes hard Gumbel-Softmax~\cite{Gumbel}, $\gamma_h>0$ is the selection temperature, and $[\cdot]_1$ selects the first entry of the output vector, yielding $d_h=1$ for support and $d_h=0$ for insufficient support. At inference, the model selects the state with the higher score.

For a candidate content token $t_k^u$ from source modality $u$, let $d_{\mathrm s}=d_{tv}(t_k^u,F^u,u)$, $d_{\mathrm t}=d_{tt}(t_k^u,T^m,m)$, and $d_{\mathrm v}=d_{tv}(t_k^u,F^m,m)$ denote its source visual, target text, and target visual support indicators, respectively. The binary selection indicator $\mu_{m\leftarrow u,k}\in\{0,1\}$ specifies whether the token is selected to supplement the representation of target modality $m$.

\begin{equation}
\mu_{m\leftarrow u,k}
=d_{\mathrm s}(1-d_{\mathrm t})(1-d_{\mathrm v}).
\label{eq:ctsc-selection}
\end{equation}

A token is selected only when its semantics receive visual support in the source modality and elicit insufficient responses from both the textual and visual features of the target modality. This criterion accounts for both the reliability of the candidate semantics and their value for supplementing the target representation.

\textbf{Local Semantic Completion.} We form the sequence $U^m$ from the features of content tokens in the two source modalities that satisfy $\mu_{m\leftarrow u,k}=1$. Using the target modality's global visual feature $f_{\mathrm{cls}}^m$ as the query, we aggregate the selected token features to obtain a local semantic update for the target representation.
\begin{equation}
\widetilde f_{\mathrm{cls}}^m
=\bar f_{\mathrm{cls}}^m+
\beta\operatorname{CA}(f_{\mathrm{cls}}^m,U^m).
\label{eq:ctsc-local-update}
\end{equation}

$\operatorname{CA}$ denotes cross-attention, and $\beta$ controls the strength of local semantic supplementation. This enables each modality to selectively incorporate reliable identity cues that are more effectively captured by other modalities and complement its own visual representation.

\subsection{Objective Function}

Following prior work, we optimize the model using an identity classification loss and a triplet loss~\cite{Triplet}. The overall objective function is formulated as:
\begin{equation}
\mathcal L_{\mathrm{final}}
=
\mathcal L_{\mathrm{id}}
+
\mathcal L_{\mathrm{tri}}.
\end{equation}

\section{Experiments}

\subsection{Comparison with State-of-the-Art Methods}

We evaluate CTRL on three public multimodal vehicle ReID datasets, MSVR310, RGBNT100, and WMVeID863, in terms of mAP and Rank-$K$ accuracy. Dataset statistics, evaluation protocols, and implementation details are provided in Section~\ref{app:experimental-settings} of the supplementary material. 

Tables~\ref{tab:comparison-msvr-four-compact} and~\ref{tab:comparison-msvr310} compare CTRL with existing single-modal and multimodal vehicle ReID methods on the three datasets. CTRL achieves the best mAP on all three datasets and the best Rank-1 accuracy on MSVR310 and WMVeID863. On MSVR310, CTRL ranks first across all four metrics, achieving 67.6\% mAP and 81.2\% Rank-1 accuracy. It surpasses DCG by 4.7 points in mAP and NEXT by 2.2 points in Rank-1 accuracy. On RGBNT100, CTRL achieves 89.2\% mAP and 98.1\% Rank-1 accuracy, improving the best reported mAP by 1.0 points while remaining competitive in Rank-1 accuracy. On WMVeID863, it reaches 73.1\% mAP and 81.0\% Rank-1 accuracy, exceeding the previous best results by 1.7 and 0.9 points, respectively.

\subsection{Ablation Studies}

To evaluate ITFR and CTSC, we use a CLIP-based baseline on MSVR310 and WMVeID863. Module ablations compare retrieval performance and model complexity across configurations, while a component ablation examines ITFR routing.

\begin{table}[!t]
\centering
\caption{Comparison on RGBNT100 and WMVeID863 (\%). The best and second-best results are shown in \textbf{bold} and \underline{underlined}, respectively. A dash denotes an unavailable result. $\dagger$ denotes CLIP-based methods, $*$ denotes ViT-based methods, and unmarked methods are CNN-based.}
\label{tab:comparison-msvr-four-compact}
\renewcommand{\arraystretch}{0.96}
\small
\setlength{\tabcolsep}{2.9pt}
\resizebox{\columnwidth}{!}{%
\begin{tabular}{cllcccc}
\toprule
& \multirow{2}{*}{\textbf{Methods}} & \multirow{2}{*}{\textbf{Venue}} & \multicolumn{2}{c}{\textbf{RGBNT100}} & \multicolumn{2}{c}{\textbf{WMVeID863}} \\
\cmidrule(lr){4-5}\cmidrule(lr){6-7}
& & & mAP & R-1 & mAP & R-1 \\
\midrule
\multirow{4}{*}{\rotatebox[origin=c]{90}{Single}}
 & BoT~\citep{BoT} & CVPRW'19 & 78.0 & 95.1 & 51.1 & 55.7 \\
 & OSNet~\citep{OSNet} & ICCV'19 & 75.0 & 95.6 & 42.9 & 46.8 \\
 & AGW~\citep{AGW} & TPAMI'22 & 73.1 & 92.7 & 30.3 & 35.3 \\
 & TransReID\textsuperscript{*}~\citep{TransReID} & ICCV'21 & 75.6 & 92.9 & 67.0 & 74.7 \\
\midrule
\multirow{13}{*}{\rotatebox[origin=c]{90}{Multimodal}}
 & HAMNet~\citep{HAMNet} & AAAI'20 & 74.5 & 93.3 & 45.6 & 48.5 \\
 & PFNet~\citep{PFNet} & AAAI'21 & 68.1 & 94.1 & 50.1 & 55.9 \\
 & IEEE~\citep{IEEE} & AAAI'22 & 61.3 & 87.8 & 45.9 & 48.6 \\
 & TOP-ReID\textsuperscript{*}~\citep{TOPReID} & AAAI'24 & 81.2 & 96.4 & 67.7 & 75.3 \\
 & DeMo\textsuperscript{$\dagger$}~\citep{DeMo} & AAAI'25 & 86.2 & 97.6 & 68.8 & 77.2 \\
 & IDEA\textsuperscript{$\dagger$}~\citep{IDEA} & CVPR'25 & 87.2 & 96.5 & -- & -- \\
 & ICPL-ReID\textsuperscript{$\dagger$}~\citep{ICPL} & TMM'26 & 87.0 & \textbf{98.6} & 67.2 & 74.0 \\
 & Signal\textsuperscript{$\dagger$}~\citep{Signal} & AAAI'26 & 86.3 & 97.6 & 67.8 & 76.2 \\
 & PEFT-BoA\textsuperscript{$\dagger$}~\citep{PEFTBoA} & AAAI'26 & 85.1 & 97.8 & 68.8 & 75.4 \\
 & CCL\textsuperscript{$\dagger$}~\citep{CCL} & ICML'26 & 88.0 & 98.0 & -- & -- \\
 & DCG\textsuperscript{$\dagger$}~\citep{DCG} & TCSVT'26 & 87.6 & 97.6 & \underline{71.4} & \underline{80.1} \\
 & PRISM\textsuperscript{$\dagger$}~\citep{PRISM} & TIP'26 & 86.1 & 97.8 & 70.7 & 78.1 \\
 & NEXT\textsuperscript{$\dagger$}~\citep{NEXT} & TIFS'26 & \underline{88.2} & 97.7 & 70.9 & 77.8 \\
\midrule
\rowcolor{black!7}
 & \textbf{CTRL}\textsuperscript{$\dagger$} & \textbf{Ours} & \textbf{89.2} & \underline{98.1} & \textbf{73.1} & \textbf{81.0} \\
\bottomrule
\end{tabular}}
\end{table}

\textbf{Effects of Key Modules.} Table~\ref{tab:ablation} shows that ITFR and CTSC individually improve the baseline mAP and Rank-1 accuracy on MSVR310 from 53.2\% and 70.4\% to 58.8\% and 73.6\%, and to 63.9\% and 77.7\%, respectively. Their combination reaches 67.6\% mAP and 81.2\% Rank-1 accuracy, improving the baseline by 14.4 and 10.8 points. On WMVeID863, ITFR and CTSC individually achieve 70.5\% and 78.1\%, and 71.4\% and 79.0\%, while their combination reaches 73.1\% and 81.0\%, improving the baseline by 3.4 and 3.6 points. These results demonstrate the effectiveness and complementarity of ITFR and CTSC.

\textbf{Model Complexity.} As shown in Table~\ref{tab:ablation}, the full model increases the parameter count from 86.38 M to 89.86 M and FLOPs from 33.29 G to 35.55 G, corresponding to increases of only 4.0\% and 6.8\%, respectively. These results show that CTRL achieves substantial performance gains while introducing only modest increases in model size and computational cost relative to the baseline.

\textbf{Effect of ITFR Routing Components.} Table~\ref{tab:itfr-routing-ablation} analyzes the effect of text guidance and visual scoring on ITFR routing. Using visual scoring or text guidance alone yields 66.9\% and 64.6\% mAP, respectively; combining the two raises mAP and Rank-1 accuracy to 67.6\% and 81.2\%. These results show that visual scoring and text guidance provide complementary cues for ITFR routing, jointly improving the identification of identity-discriminative patches and the resulting retrieval performance.

\begin{table}[!t]
\centering
\caption{Comparison on MSVR310 (\%). The best and second-best results are shown in \textbf{bold} and \underline{underlined}, respectively. A dash denotes an unavailable result. $\dagger$ denotes CLIP-based methods, $*$ denotes ViT-based methods, and unmarked methods are CNN-based.}
\label{tab:comparison-msvr310}
\renewcommand{\arraystretch}{0.96}
\small
\setlength{\tabcolsep}{2.9pt}
\resizebox{\columnwidth}{!}{%
\begin{tabular}{cllcccc}
\toprule
& \multirow{2}{*}{\textbf{Methods}} & \multirow{2}{*}{\textbf{Venue}} & \multicolumn{4}{c}{\textbf{MSVR310}} \\
\cmidrule(lr){4-7}
& & & mAP & R-1 & R-5 & R-10 \\
\midrule
\multirow{4}{*}{\rotatebox[origin=c]{90}{Single}}
 & BoT~\citep{BoT} & CVPRW'19 & 23.5 & 38.4 & 56.8 & 64.8 \\
 & OSNet~\citep{OSNet} & ICCV'19 & 28.7 & 44.8 & 66.2 & 73.1 \\
 & AGW~\citep{AGW} & TPAMI'22 & 28.9 & 46.9 & 64.3 & 70.7 \\
 & TransReID\textsuperscript{*}~\citep{TransReID} & ICCV'21 & 26.9 & 43.5 & 62.4 & 70.7 \\
\midrule
\multirow{13}{*}{\rotatebox[origin=c]{90}{Multimodal}}
 & HAMNet~\citep{HAMNet} & AAAI'20 & 27.1 & 42.3 & 61.6 & 69.5 \\
 & PFNet~\citep{PFNet} & AAAI'21 & 23.5 & 37.4 & 57.0 & 67.3 \\
 & IEEE~\citep{IEEE} & AAAI'22 & 21.0 & 41.0 & 57.7 & 65.0 \\
 & TOP-ReID\textsuperscript{*}~\citep{TOPReID} & AAAI'24 & 35.9 & 44.6 & -- & -- \\
 & DeMo\textsuperscript{$\dagger$}~\citep{DeMo} & AAAI'25 & 49.2 & 59.8 & -- & -- \\
 & IDEA\textsuperscript{$\dagger$}~\citep{IDEA} & CVPR'25 & 47.0 & 62.4 & -- & -- \\
 & ICPL-ReID\textsuperscript{$\dagger$}~\citep{ICPL} & TMM'26 & 56.9 & 77.7 & 87.6 & 91.5 \\
 & Signal\textsuperscript{$\dagger$}~\citep{Signal} & AAAI'26 & 53.6 & 71.9 & -- & -- \\
 & PEFT-BoA\textsuperscript{$\dagger$}~\citep{PEFTBoA} & AAAI'26 & 57.4 & 74.5 & -- & -- \\
 & CCL\textsuperscript{$\dagger$}~\citep{CCL} & ICML'26 & 53.8 & 69.5 & -- & -- \\
 & DCG\textsuperscript{$\dagger$}~\citep{DCG} & TCSVT'26 & \underline{62.9} & 77.5 & \underline{91.7} & \underline{94.2} \\
 & PRISM\textsuperscript{$\dagger$}~\citep{PRISM} & TIP'26 & 47.6 & 64.8 & -- & -- \\
 & NEXT\textsuperscript{$\dagger$}~\citep{NEXT} & TIFS'26 & 60.8 & \underline{79.0} & 89.2 & 92.2 \\
\midrule
\rowcolor{black!7}
 & \textbf{CTRL}\textsuperscript{$\dagger$} & \textbf{Ours} & \textbf{67.6} & \textbf{81.2} & \textbf{92.6} & \textbf{95.4} \\
\bottomrule
\end{tabular}}
\end{table}

\subsection{More Analysis}

\textbf{Feature Distribution.} Figure~\ref{fig:tsne-distribution} presents a t-SNE~\cite{tSNE} visualization of the identity features learned by the baseline, Baseline+ITFR, and the full model. Compared with Figure~\ref{fig:tsne-distribution}(a), introducing ITFR makes features of the same identity more compact in Figure~\ref{fig:tsne-distribution}(b). Further incorporating CTSC yields clearer separation between different identities in Figure~\ref{fig:tsne-distribution}(c). As highlighted by the dashed circles, the full model produces more compact and distinct identity clusters, demonstrating the effectiveness of the two modules in learning discriminative representations.

\textbf{ITFR Activation Layer and retention ratio Analysis.} Figure~\ref{fig:itfr-layer-retention-ratio-analysis} analyzes the effect of the enabled ITFR layer and the retention ratio $\kappa$. When the layer is shallow, both mAP and Rank-1 remain low, as the features have not yet formed stable identity semantics and routing decisions lack a reliable basis; performance improves steadily as the layer deepens and peaks at the tenth layer. When $\kappa$ is small, only a few patches are assigned to the identity-discriminative set, so some patches that carry identity cues are also assigned to the weak-identity set, which hurts performance. As $\kappa$ increases, performance rises and peaks between 0.75 and 0.85; higher $\kappa$ degrades results, indicating that an overly wide protected set also admits background, occlusion, and other noisy regions, which weakens the routing constraint.

\textbf{Effectiveness of Description Quality.} Table~\ref{tab:caption-type-comparison} compares different texts in IDEA and CTRL. Compared with IDEA-Text and NEXT-Text, our generated text attains higher mAP and Rank-1 accuracy on both models. CTRL with our text reaches 67.6\% mAP and 81.2\% Rank-1, exceeding CTRL with NEXT-Text by 5.5 and 5.7 points, respectively. Our generated text has an average length of 56.99 words, essentially the same as IDEA-Text (56.00) and clearly shorter than NEXT-Text (71.36).
These results show that our consistency-aware text generation pipeline provides more effective identity semantics while maintaining compact descriptions.
The gains on both IDEA and CTRL indicate that this benefit is not tied to a specific model.

\textbf{Parameter Analysis.} Figure~\ref{fig:lambda-beta-analysis} shows how $\lambda$ and $\beta$ jointly affect retrieval performance on MSVR310. Performance remains strong and stable when $\lambda$ lies in $[0.8, 2]$ and $\beta$ lies in $[1, 8]$; very small or large $\lambda$ values and very small $\beta$ values reduce performance.

\begin{table}[!t]
\centering
\renewcommand{\arraystretch}{1.10}
\caption{Ablation studies of different modules on vehicle datasets MSVR310 and WMVeID863.}
\label{tab:ablation}
\small
\setlength{\tabcolsep}{1.6pt}
\resizebox{\columnwidth}{!}{%
\begin{tabular}{ccc*{2}{w{c}{22pt}}*{2}{w{c}{24pt}}cc}
\toprule
\multirow{2}{*}{\textbf{Index}} & \multicolumn{2}{c}{\textbf{Modules}} & \multicolumn{2}{c}{\textbf{MSVR310}} & \multicolumn{2}{c}{\textbf{WMVeID863}} & \textbf{Params} & \textbf{FLOPs} \\
\cmidrule(lr){2-3}\cmidrule(l{2pt}r{2pt}){4-5}\cmidrule(l{2pt}r{2pt}){6-7}\cmidrule(lr){8-8}\cmidrule(lr){9-9}
& ITFR & CTSC & mAP & R-1 & mAP & R-1 & M & G \\
\midrule
(a) & \(\times\) & \(\times\) & 53.2 & 70.4 & 69.7 & 77.4 & 86.38 & 33.29 \\
(b) & \(\checkmark\) & \(\times\) & 58.8 & 73.6 & 70.5 & 78.1 & 86.97 & 34.36 \\
(c) & \(\times\) & \(\checkmark\) & 63.9 & 77.7 & 71.4 & 79.0 & 89.27 & 34.48 \\
\rowcolor{black!7}
(d) & \(\checkmark\) & \(\checkmark\) & \textbf{67.6} & \textbf{81.2} & \textbf{73.1} & \textbf{81.0} & 89.86 & 35.55 \\
\bottomrule
\end{tabular}}
\end{table}

\begin{table}[!t]
\centering
\renewcommand{\arraystretch}{1.10}
\caption{Ablation of ITFR routing components on MSVR310 and WMVeID863.}
\label{tab:itfr-routing-ablation}
\small
\setlength{\tabcolsep}{1.50pt}
\resizebox{\columnwidth}{!}{%
\begin{tabular}{ccccccc}
\toprule
\multirow{2}{*}{\textbf{Index}} & \multicolumn{2}{c}{\textbf{ITFR}} & \multicolumn{2}{c}{\textbf{MSVR310}} & \multicolumn{2}{c}{\textbf{WMVeID863}} \\
\cmidrule(lr){2-3}\cmidrule(lr){4-5}\cmidrule(lr){6-7}
& Text Scoring & Visual Scoring & mAP & R-1 & mAP & R-1 \\
\midrule
(a) & $\checkmark$ & $\times$ & 64.6 & 76.0 & 70.9 & 78.1 \\
(b) & $\times$ & $\checkmark$ & 66.9 & 78.2 & 71.9 & 79.5 \\
\rowcolor{black!7}
(c) & $\checkmark$ & $\checkmark$ & \textbf{67.6} & \textbf{81.2} & \textbf{73.1} & \textbf{81.0} \\
\bottomrule
\end{tabular}}
\end{table}

\begin{figure*}[!t]
\centering
\renewcommand{\arraystretch}{1.10}
\begin{minipage}[t]{\columnwidth}
\vspace{0pt}\captionsetup{type=figure}\centering
\includegraphics[width=\linewidth]{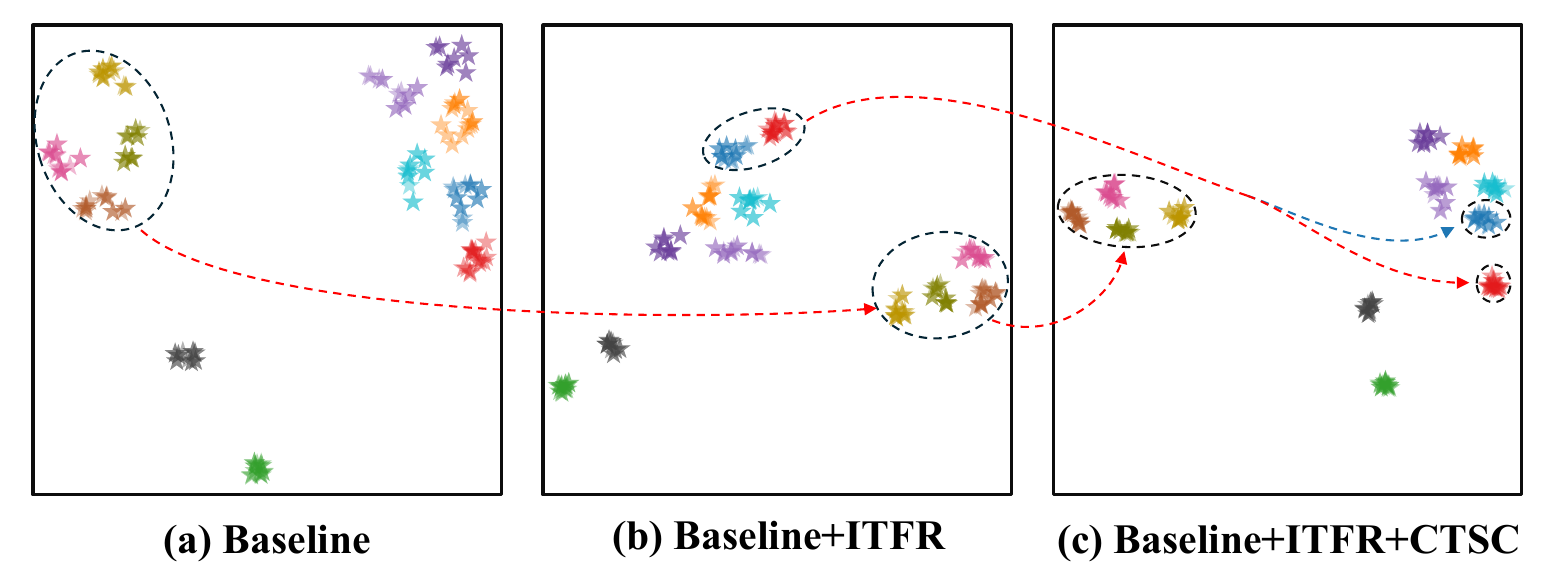}
\caption{t-SNE visualization of feature distributions, with identities coded by distinct colors.}
\label{fig:tsne-distribution}
\end{minipage}\hfill
\begin{minipage}[t]{\columnwidth}
\vspace{0pt}\captionsetup{type=figure}\centering
\includegraphics[width=\linewidth]{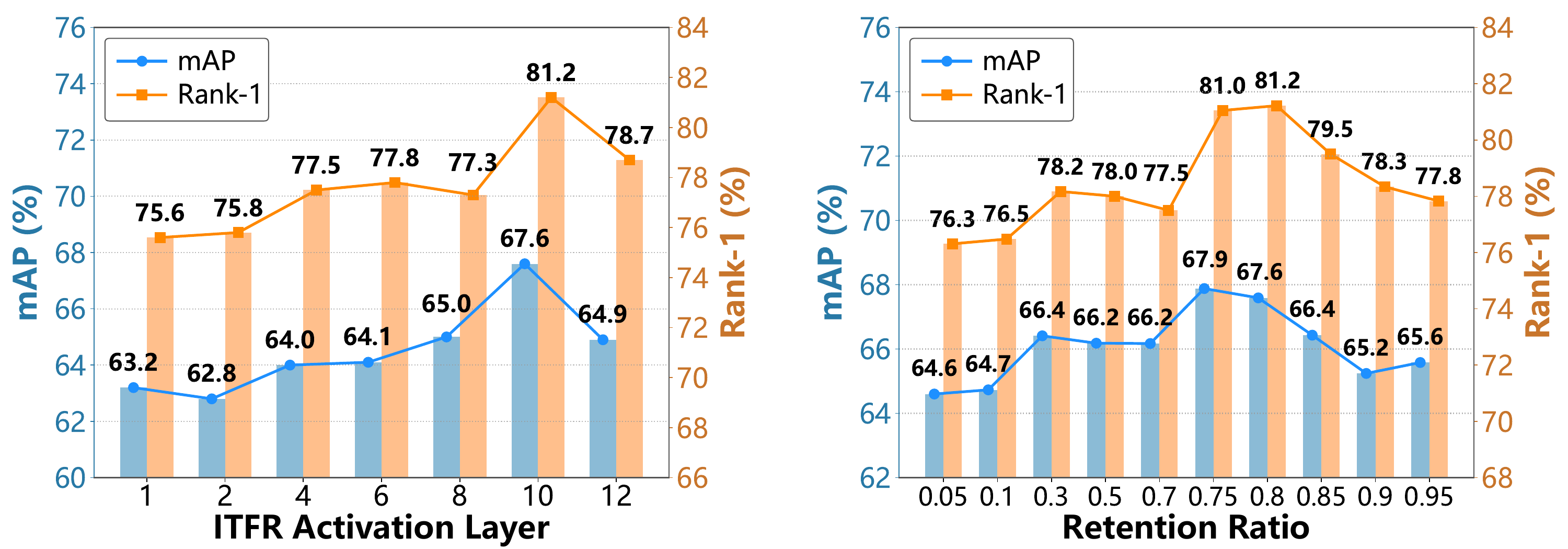}
\caption{Effects of the ITFR activation layer and retention ratio on MSVR310.}
\label{fig:itfr-layer-retention-ratio-analysis}
\end{minipage}
\par\medskip
\begin{minipage}[t]{\columnwidth}
\vspace{0pt}\captionsetup{type=figure}\centering
\includegraphics[width=\linewidth]{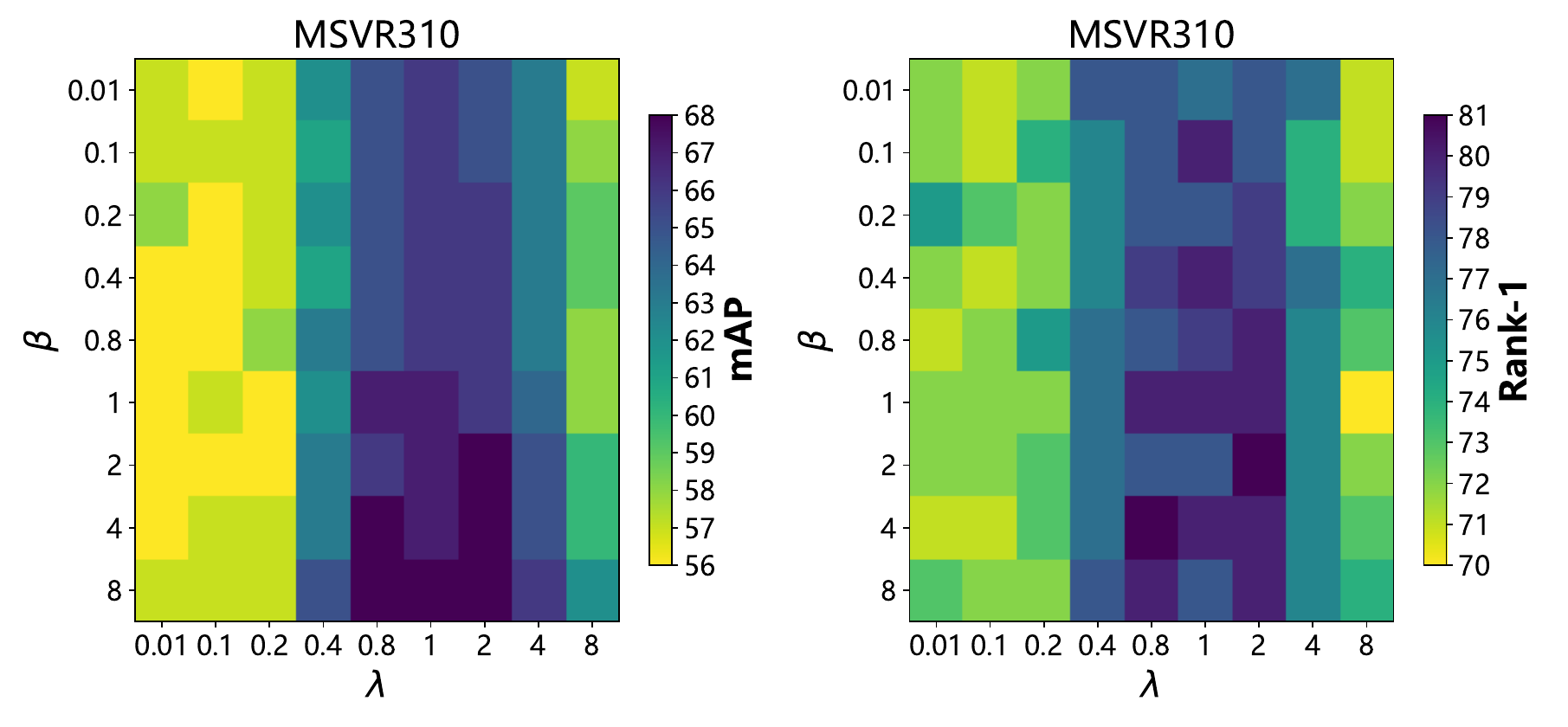}
\caption{Parameter sensitivity of $\lambda$ and $\beta$ on MSVR310.}
\label{fig:lambda-beta-analysis}
\end{minipage}\hfill
\begin{minipage}[t]{\columnwidth}
\vspace{0pt}\captionsetup{type=table}\centering
\caption{Description-type comparison across IDEA and CTRL on MSVR310. Mean words denotes average description length.}
\label{tab:caption-type-comparison}
\small
\setlength{\tabcolsep}{4.70pt}
\resizebox{\columnwidth}{!}{%
\begin{tabular}{l*{4}{w{c}{22pt}}c}
\toprule
\multirow{2}{*}{\textbf{Description Type}}
& \multicolumn{2}{c}{\textbf{IDEA}}
& \multicolumn{2}{c}{\textbf{CTRL (Ours)}}
& \multirow{2}{*}{\shortstack{Mean\\words}} \\
\cmidrule(lr){2-3}\cmidrule(lr){4-5}
& mAP & R-1 & mAP & R-1 & \\
\midrule
IDEA-Text & 47.7 & 62.7 & 51.0 & 68.0 & 56.00 \\
NEXT-Text & 52.0 & 66.6 & 62.1 & 75.5 & 71.36 \\
\rowcolor{black!7}
\textbf{Ours-Text} & \textbf{56.3} & \textbf{68.8} & \textbf{67.6} & \textbf{81.2} & 56.99 \\
\bottomrule
\end{tabular}}
\end{minipage}
\par\medskip
\begin{minipage}[t]{\columnwidth}
\vspace{0pt}\captionsetup{type=figure}\centering
\includegraphics[width=\linewidth]{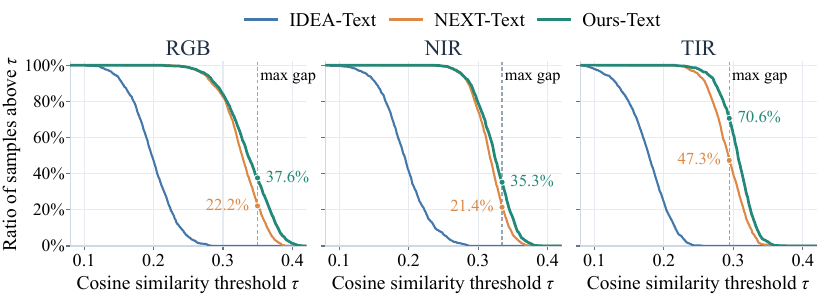}
\caption{Image--text cosine similarity distributions on MSVR310. Curves show the percentage of samples with image--text cosine similarity at least $\tau$. Higher curves indicate stronger alignment. In each modality, the dashed line marks the threshold with the largest percentage gap between Ours-Text and NEXT-Text, with their respective percentages annotated.}
\label{fig:text-image-similarity}
\end{minipage}\hfill
\begin{minipage}[t]{\columnwidth}
\vspace{0pt}\captionsetup{type=table}\centering
\caption{Cross-modal attribute-value consistency rates on MSVR310 (\%). For each sample, we ask an MLLM to compare the RGB, NIR, and TIR descriptions and determine whether they assign conflicting values to any vehicle attribute mentioned in at least two descriptions. Each entry reports the percentage of samples with no detected conflicts. The All row reports this rate over the combined training and test sets.}
\label{tab:cross-consistency-eval}
\small
\setlength{\tabcolsep}{2.5pt}
\begin{tabular*}{\linewidth}{@{\extracolsep{\fill}}lccc@{}}
\toprule
\textbf{Split} & \textbf{IDEA-Text} & \textbf{NEXT-Text} & \textbf{Ours-Text} \\
\midrule
Train & 9.40 & 0.10 & \textbf{100.00} \\
Test & 9.38 & 0.00 & \textbf{100.00} \\
All & 9.39 & 0.05 & \textbf{100.00} \\
\bottomrule
\end{tabular*}
\end{minipage}
\par\vspace{-12pt}
\end{figure*}

\textbf{Intra-modal Image-Text Consistency Analysis.} Figure~\ref{fig:text-image-similarity} compares the cosine similarity distributions between generated descriptions and their corresponding modality images on MSVR310. Ours-Text retains a higher proportion of high-similarity pairs across RGB, NIR, and TIR. At the threshold with the largest gap in TIR, this proportion reaches 70.6\%, compared with 47.3\% for NEXT-Text. These results indicate stronger semantic alignment between our descriptions and their corresponding images, supporting improved intra-modal image-text consistency.

\textbf{Cross-modal Attribute-Value Consistency Analysis.} Table~\ref{tab:cross-consistency-eval} reports an MLLM's assessment of whether the RGB, NIR, and TIR descriptions of each MSVR310 sample agree on shared attribute values. Further evaluation details are provided in Section~\ref{app:cross-consistency-eval} of the supplementary material. Our pipeline first unifies attribute values and then selects visible attributes for each modality, ensuring agreement by design. Across all samples, Ours-Text achieves 100\% consistency, compared with 9.39\% for IDEA-Text and 0.05\% for NEXT-Text. These results confirm that our pipeline improves cross-modal attribute-value consistency.

\section{Conclusion}

This paper revisits how generated text is used in multimodal vehicle ReID and identifies two non-exclusive roles, namely serving as a semantic reference to guide models to focus on corresponding visual cues and supplying identity information to visual features. Thus, we propose CTRL, a consistency-aware text-driven representation learning framework. Its text generation pipeline explicitly considers both intra-modal image-text consistency and cross-modal attribute-value consistency, producing descriptions that are supported by their corresponding images and agree on the values of shared attributes. ITFR uses visual features and corresponding descriptions to assess the identity relevance of image patches and selects patches accordingly. During visual encoding, the CLS token and the selected patches attend only to tokens within the set they form, suppressing interference from weak-identity information. CTSC jointly considers the degree of source-modality support and the strength of target-modality responses to select reliable complementary cues for cross-modal identity supplementation. Extensive experiments on three public multimodal vehicle ReID benchmarks demonstrate reliable performance improvements over existing methods.

{
    \small
    \bibliographystyle{ieeenat_fullname}
    \bibliography{main}
}

\clearpage
\appendix
\maketitlesupplementary
\renewcommand{\theHfigure}{supp.\arabic{figure}}
\renewcommand{\theHtable}{supp.\arabic{table}}

\section{Overview}

This supplementary material describes how CTRL's modality-specific vehicle descriptions are generated, details the experimental settings, and presents additional experimental results and visualizations. It is organized as follows:

\begin{enumerate}
    \item \textbf{Text Generation Pipeline Details}
    \begin{itemize}
        \item Attribute Value and Visibility Predictions
        \item Attribute Value Unification and Visibility Aggregation
        \item Modality-Specific Attribute Selection and Description Generation
    \end{itemize}
    \item \textbf{Experimental Settings}
    \begin{itemize}
        \item Datasets and Evaluation Protocols
        \item Implementation Details
    \end{itemize}
    \item \textbf{Additional Experimental Results}
    \begin{itemize}
        \item Consistency Evaluation of Generated Descriptions
        \item Effect of Consistency on Retrieval Performance
        \item Visualization of ITFR Routing
        \item Cosine similarity distribution visualization
        \item Retrieval Results for Module Ablations
        \item Retrieval Results with Different Generated Texts
    \end{itemize}
\end{enumerate}

These supplementary analyses complement the paper's main experimental results and provide further empirical support for the effectiveness of CTRL in multimodal vehicle re-identification.

\section{Text Generation Pipeline Details}\label{app:text-generation-detail}

\begin{figure*}[t]
  \centering
  \includegraphics[
    width=\textwidth,
    height=0.66\textheight,
    keepaspectratio,
    trim=0 1 0 1,
    clip
  ]{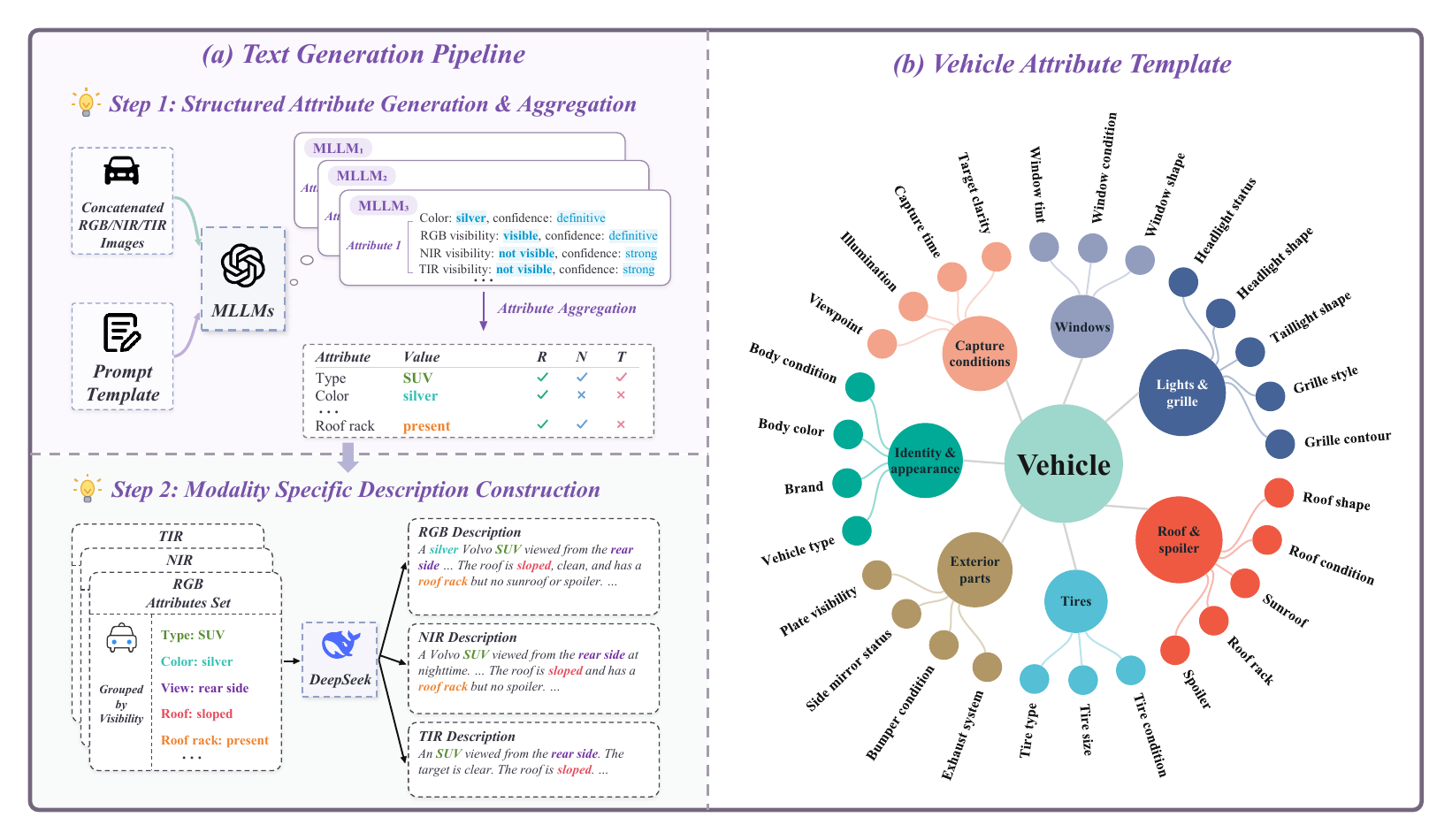}
  \vspace{-15pt}
  \caption{Overview of the consistency-aware text generation pipeline and predefined vehicle attribute template. (a) The figure illustrates a two-stage pipeline in which structured attribute outputs are generated and aggregated before modality-specific descriptions are constructed. (b) The figure depicts the vehicle attribute template, which organizes the attributes to be described into seven groups covering identity and appearance, capture conditions, windows, lights and grille, roof and spoiler, tires, and exterior parts.}
  \label{fig:supp-pipeline-template}
\vspace{-8pt}
\end{figure*}

This section describes the text generation process in detail. As shown in Figure~\ref{fig:supp-pipeline-template}, panel (a) presents the overall pipeline from attribute generation to the three modality descriptions, while panel (b) provides the vehicle attribute template, listing the attributes to be described. We provide the RGB, NIR, and TIR images of the same vehicle, together with this template, to multiple multimodal large language models (MLLMs). Each model examines all three images together and outputs results for the same attribute slots, allowing the outputs of different models to be aligned and aggregated attribute by attribute. We then determine unified attribute values, form a subset for each modality according to attribute visibility, and generate the corresponding descriptions.

\subsection{Attribute Value and Visibility Predictions}

Let $M$ be the number of models and $J$ the number of predefined attributes. Let $e\in\{1,\ldots,M\}$ denote the model index, $j\in\{1,\ldots,J\}$ the attribute index, and $m\in\{R,N,T\}$ the modality, where $R$, $N$, and $T$ represent RGB, NIR, and TIR. For attribute $j$, model $e$ provides a candidate value $a_j^{(e)}$ and its confidence $w_j^{(e)}$. For this candidate value, the model also provides a visibility judgment $o_{m,j}^{(e)}\in\{0,1\}$ and its confidence $w_{m,j}^{(e)}$ for each modality $m$. The judgment equals one when the image of modality $m$ can independently verify the candidate value and zero when it cannot.

A visibility judgment concerns the complete semantics formed by an attribute and its candidate value. Although each model examines all three images together, its judgment of whether a given modality can verify the value must rely only on visual information from that modality, without borrowing image evidence from the other modalities. Thus, the same attribute value may be visible in one modality but not in another. Visibility judgments may also differ across samples of the same identity.

Both types of confidence are expressed using four levels, \texttt{weak}, \texttt{moderate}, \texttt{strong}, and \texttt{definitive}. During the aggregation process, the mapping $\Phi$ assigns these levels weights of $0.25$, $0.50$, $0.75$, and $1.00$, respectively. These weights are used for the sole purpose of combining the judgments of multiple models and do not appear in the final attribute sets or natural-language descriptions.

\subsection{Attribute Value Unification and Visibility Aggregation}

Different models may provide different candidate values for the same attribute. Let $a$ be any candidate value proposed by the models for attribute $j$, and let $\mathbf{1}[\cdot]$ denote the indicator function, which equals one when the enclosed condition holds and zero otherwise. The mapping $\Phi$ converts the models' confidence levels into the numerical weights defined above. We denote the confidence-weighted support score for candidate $a$ by $S_j(a)$ and compute it as

\begin{equation}
S_j(a)
=
\frac{1}{M}\sum_{e=1}^{M}
\mathbf{1}[a_j^{(e)}=a]\,\Phi(w_j^{(e)}).
\end{equation}

A model that does not support $a$ contributes zero, while the denominator remains the total number of models, $M$. Thus, $S_j(a)$ reflects both the number of supporting models and the confidence of their judgments. We obtain the unified value $a_j$ for attribute $j$ by maximizing $S_j(a)$ over the candidate values proposed by the models:

\begin{equation}
a_j=\arg\max_a S_j(a).
\end{equation}

If multiple candidate values share the highest score, manual review is required to select among them. In practice, however, no such ties occurred during description generation. All three modalities use the same $a_j$ rather than determining attribute values independently. This prevents the descriptions of the same vehicle from assigning conflicting values to a shared attribute.

Each model's visibility judgments concern the candidate value proposed by that model. After determining $a_j$, we aggregate visibility judgments using only models whose candidate value for attribute $j$ equals $a_j$. We denote the set of their model indices by $\mathcal I_j$ and define it as follows:

\begin{equation}
\mathcal I_j=\{e\mid 1\leq e\leq M,\ a_j^{(e)}=a_j\}.
\end{equation}

For modality $m$ and attribute $j$, let $o\in\{0,1\}$ denote either of the two possible visibility judgments for the unified value $a_j$. Here, $o=1$ means that the modality image can independently verify the unified value $a_j$, whereas $o=0$ means that it cannot. We compute a separate confidence-weighted support score for each judgment: $S_{m,j}(1)$ for the judgment that $a_j$ can be verified and $S_{m,j}(0)$ for the judgment that it cannot. Both scores are computed using the following expression:

\begin{equation}
S_{m,j}(o)
=
\frac{1}{M}\sum_{e\in\mathcal I_j}
\mathbf{1}[o_{m,j}^{(e)}=o]\,\Phi(w_{m,j}^{(e)}).
\end{equation}

Here, $o_{m,j}^{(e)}$ is model $e$'s judgment, while $o$ is the outcome being evaluated. If model $e$ judges the value to be verifiable, its confidence weight $\Phi(w_{m,j}^{(e)})$ contributes to $S_{m,j}(1)$; otherwise, the weight contributes to $S_{m,j}(0)$. The denominator remains $M$, but only models in $\mathcal I_j$ contribute. When the two scores differ, we select the judgment with the higher score to obtain the final visibility $o_{m,j}$ of $a_j$ in modality $m$:

\begin{equation}
o_{m,j}
=
\arg\max_{o\in\{0,1\}}S_{m,j}(o).
\end{equation}

If the two scores are equal, we set $o_{m,j}=0$. Applying the calculation to RGB, NIR, and TIR separately yields the selected value's visibility in each modality.

\subsection{Modality-Specific Attribute Selection and Description Generation}

We define the unified attribute set $\mathcal E$ by pairing each attribute index $j$ with its selected value $a_j$:

\begin{equation}
\mathcal E=\{(j,a_j)\mid 1\leq j\leq J\}.
\end{equation}

\begin{figure*}[!t]
\centering
\includegraphics[width=0.94\linewidth]{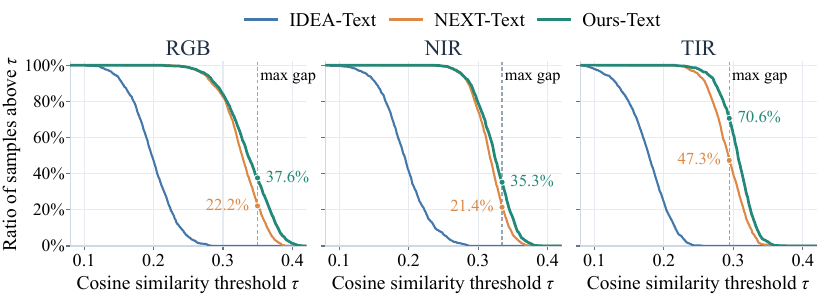}
 \vspace{-6pt}
\caption{Image--text cosine similarity distributions on MSVR310. Curves show the percentage of samples with image--text cosine similarity at least $\tau$. Higher curves indicate stronger alignment. In each modality, the dashed line marks the threshold with the largest percentage gap between Ours-Text and NEXT-Text, with their respective percentages annotated.}
\label{fig:supp-text-image-similarity}
 \vspace{-10pt}
\end{figure*}

For each modality $m$, let $\mathcal E_m$ denote the subset containing only attribute-value pairs that can be verified from that modality's image. We construct $\mathcal E_m$ by retaining the pairs in $\mathcal E$ for which the final visibility judgment is $o_{m,j}=1$:

\begin{equation}
\mathcal E_m
=
\{(j,a_j)\in\mathcal E\mid o_{m,j}=1\},
\qquad m\in\{R,N,T\}.
\end{equation}

The three subsets may share attributes or retain different attributes. Shared attributes can be verified in multiple modalities, whereas the remaining attributes reflect the different visual information available in each modality's image. Regardless of which subsets contain an attribute, its value comes from the unified set $\mathcal E$ and does not change across modalities.

Let $G$ be the text generation model, $P_m$ the prompt for modality $m$, and $D_m$ the resulting description. Given the selected attribute set $\mathcal E_m$ and the prompt $P_m$, the model generates $D_m$ as follows:

\begin{equation}
D_m=G(\mathcal E_m,P_m),
\qquad m\in\{R,N,T\}.
\end{equation}

Generation is instructed to express only attributes in $\mathcal E_m$, without changing their selected values or adding information outside the subset. Each modality-specific subset inherits unified attribute values and is filtered according to visibility judgments. Thus, the three descriptions are constructed to agree on shared attributes and to contain only information judged to be verifiable from their corresponding modality images.

\section{Experimental Settings}
\label{app:experimental-settings}

\subsection{Datasets and Evaluation Protocols}

\textbf{Datasets.} We evaluate our method on three public multimodal vehicle ReID datasets, namely MSVR310~\cite{CCNet}, RGBNT100~\cite{HAMNet}, and WMVeID863~\cite{FACENet}. We use Qwen-3.5-Plus and GPT-5 to generate confidence-graded vehicle attributes and modality visibility judgments, and DeepSeek-V4-Flash to produce final modality-specific descriptions. MSVR310 contains 2,087 image triplets from 310 vehicle identities. We use 1,032 triplets from 155 identities for training and 1,055 triplets from the remaining 155 identities for testing. RGBNT100 contains 17,250 image triplets from 100 vehicle identities, with 8,675 triplets from 50 identities for training and 8,575 triplets from the other 50 identities for testing. WMVeID863 contains image triplets from 863 vehicle identities captured across eight camera views under diverse illumination conditions. We use 603 identities for training and the remaining 260 for testing to evaluate cross-spectral generalization.

\textbf{Evaluation Protocols.} We use mean Average Precision (mAP) and Cumulative Matching Characteristics (CMC) at Rank-$K$, where $K=1,5,10$, to evaluate the retrieval performance of our method.

\begin{figure*}[!t]
\centering
\includegraphics[width=0.8\linewidth]{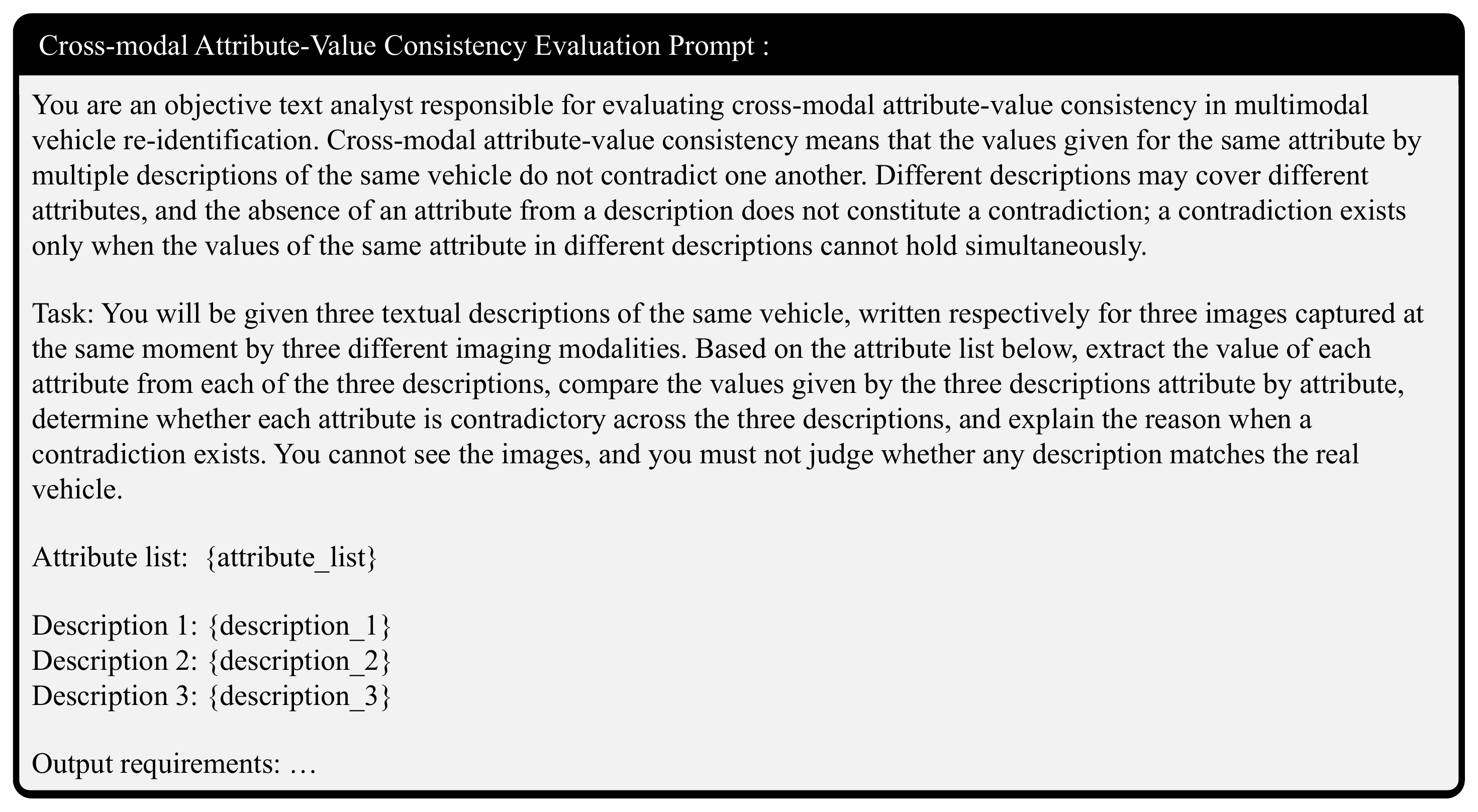}
\caption{Prompt template excerpt for evaluating cross-modal attribute-value consistency. \texttt{\{attribute\_list\}} is replaced by the attribute names in the attribute template of each method, and \texttt{\{description\_1\}}, \texttt{\{description\_2\}}, and \texttt{\{description\_3\}} are replaced by the three modality descriptions of the same sample.}
\label{fig:supp-prompt-cross-consistency}
 \vspace{-6pt}
\end{figure*}

\subsection{Implementation Details}

The model is implemented in PyTorch and trained on a single NVIDIA RTX 4090 GPU. We use a pretrained CLIP~\cite{CLIP} ViT-B/16 as the visual encoder and its frozen text encoder to extract description features. All input images are resized to $128\times256$. Random horizontal flipping, padding and cropping, and random erasing~\cite{RandomErasing} are used for data augmentation. The batch size is set to 64 for all three datasets. We sample four image triplets per identity on MSVR310 and WMVeID863 and 16 image triplets per identity on RGBNT100. The model is trained for 50 epochs using the Adam optimizer~\cite{Adam}. The base learning rate is set to $3.5\times10^{-4}$ for RGBNT100 and WMVeID863 and $5\times10^{-6}$ for MSVR310. The visual encoder is fine-tuned with a learning rate of $5\times10^{-6}$ on all three datasets, while the learning rate of the ITFR router is set to $3.5\times10^{-4}$. The Adam optimizer uses a weight decay of $1\times10^{-4}$ on all three datasets.

\section{Additional Experimental Results}

\subsection{Consistency Evaluation of Generated Descriptions}\label{app:consistency-eval}

To verify that our text generation pipeline improves both types of consistency, we compare the texts of IDEA, NEXT, and ours on MSVR310. In each evaluation, all three sets of vehicle descriptions are assessed on the same samples using the same evaluation procedure.

\subsubsection{Intra-modal Image-Text Consistency Evaluation}

\textbf{Evaluation setup.} Intra-modal image-text consistency requires that the content of each modality description be supported by its corresponding modality image. To evaluate this property, we examine how well each description matches its corresponding modality image at the feature level. We expect that if the content of a description is supported by its corresponding modality image, the description and the image are more semantically aligned, and the cosine similarity between their features is generally higher. Based on this, we use a frozen CLIP text encoder to extract features from IDEA-Text, NEXT-Text, and Ours-Text, and compute cosine similarity between the resulting text features and the corresponding modality image features. We then plot the proportion of samples with cosine similarity at least $\tau$ as a function of $\tau$.

\textbf{Results analysis.} As shown in Figure~\ref{fig:supp-text-image-similarity}, in all three modalities, the curves of our text lie above those of IDEA and NEXT overall. As the threshold increases, the curves of our text and NEXT gradually separate, and our text retains more samples in the high-similarity range. At the threshold where the gap between the two is largest, the proportions of samples whose similarity is no lower than this threshold increase from 22.2\%, 21.4\%, and 47.3\% for NEXT to 37.6\%, 35.3\%, and 70.6\% for our text in the RGB, NIR, and TIR modalities, respectively. In addition, the curves of NEXT drop to near zero earlier, whereas our text still retains some samples at higher thresholds. These results indicate that our text is more semantically aligned with its corresponding modality images and thus has higher intra-modal image-text consistency.

\subsubsection{Cross-modal Attribute-Value Consistency Evaluation}\label{app:cross-consistency-eval}

\textbf{Evaluation setup.} Cross-modal attribute-value consistency requires the modality descriptions of the same vehicle to assign mutually compatible values to the attributes they share. To evaluate this property, we use all MSVR310 samples, comprising 1,032 training and 1,055 test samples, 2,087 in total. We use DeepSeek-V4.1-Flash-1017 to evaluate the attribute-value consistency among the modality descriptions of each sample. In each evaluation, the RGB, NIR, and TIR descriptions of the same sample are input to the model together. The model extracts, attribute by attribute, the values given by the three descriptions, determines whether each attribute violates cross-modal attribute-value consistency, and provides the rationale for each judgment. The three types of text use the same prompt template, in which the attribute list is replaced by the attribute names from the attribute template of each method. The prompt template is shown in Figure~\ref{fig:supp-prompt-cross-consistency}.

\textbf{Evaluation metrics.} Let $N_{\mathrm{s}}$ be the number of evaluated samples, let $\xi_k$ denote the number of attributes in the $k$-th sample that are judged to violate cross-modal attribute-value consistency, and let $\mathbf{1}[\cdot]$ be the indicator function, which equals 1 if the condition holds and 0 otherwise. A sample satisfies cross-modal attribute-value consistency if its three modality descriptions contain no attribute-value conflict, i.e., $\xi_k=0$. We adopt the sample-level consistency rate $C_{\mathrm{samp}}$ as the evaluation metric, defined as the proportion of samples that satisfy cross-modal attribute-value consistency and computed as

\begin{equation}
C_{\mathrm{samp}}=\frac{1}{N_{\mathrm{s}}}\sum_{k=1}^{N_{\mathrm{s}}}\mathbf{1}[\xi_k=0]\times 100\%.
\end{equation}

A higher sample-level consistency rate indicates stronger cross-modal attribute-value consistency among the modality descriptions of the same vehicle. We compute the sample-level consistency rate separately on the training and test sets, where $N_{\mathrm{s}}$ is 1,032 and 1,055, respectively, and $N_{\mathrm{s}}=2{,}087$ when computed over all samples.

\begin{table}[htbp]
\centering
\caption{Cross-modal attribute-value consistency rates on MSVR310 (\%). For each sample, we ask an MLLM to compare the RGB, NIR, and TIR descriptions and determine whether they assign conflicting values to any vehicle attribute mentioned in at least two descriptions. Each entry reports the percentage of samples with no detected conflicts. The All row reports this rate over the combined training and test sets.}
\label{tab:supp-cross-consistency-eval}
\small
\renewcommand{\arraystretch}{1.10}
\setlength{\tabcolsep}{5pt}
\begin{adjustbox}{max width=\linewidth}
\begin{tabular}{lccc}
\toprule
\textbf{Split} & \textbf{IDEA-Text} & \textbf{NEXT-Text} & \textbf{Ours-Text} \\
\midrule
Train & 9.40 & 0.10 & \textbf{100.00} \\
Test & 9.38 & 0.00 & \textbf{100.00} \\
All & 9.39 & 0.05 & \textbf{100.00} \\
\bottomrule
\end{tabular}
\end{adjustbox}
\end{table}

\textbf{Results analysis.} As shown in Table~\ref{tab:supp-cross-consistency-eval}, over all samples, the sample-level consistency rates of IDEA and NEXT are only 9.39\% and 0.05\%, indicating that the three modality descriptions of the vast majority of samples contain at least one attribute-value conflict. For NEXT, only 1 of the 2,087 samples satisfies cross-modal attribute-value consistency. IDEA and NEXT determine attribute values separately for each modality, and the differences in imaging mechanisms across modalities can lead to different judgments for the same attribute, which breaks the cross-modal attribute-value consistency among the descriptions of the same vehicle. Our pipeline aggregates the candidate values from multiple MLLMs to determine a unified cross-modal value for each attribute, and the descriptions of all three modalities select attributes from this unified attribute set. The 100.00\% sample-level consistency rate of Ours-Text, observed in both the training and test sets and across all 2,087 samples, aligns with the proposed attribute-value unification strategy, indicating that the final modality-specific descriptions preserve the unified values of shared attributes.

\subsection{Effect of Consistency on Retrieval Performance}

Section~\ref{app:consistency-eval} shows that our pipeline improves both intra-modal image-text consistency and cross-modal attribute-value consistency in the descriptions it generates. Ours-Text also outperforms both IDEA-Text and NEXT-Text on each measure. In this section, we further examine the effect of each type of consistency on retrieval performance through controlled experiments.

\subsubsection{Effect of Intra-modal Image-Text Consistency}\label{app:intra-consistency-effect}

We investigate the effect of intra-modal image-text consistency on vehicle ReID by adding attributes judged not to be independently verifiable from the corresponding modality image to the modality descriptions. Following the definitions in Section~\ref{app:text-generation-detail}, $\mathcal E$ is the unified attribute set for a vehicle, $\mathcal E_m$ is the subset visible in modality $m\in\{R,N,T\}$, $a_j$ is the unified value of attribute $j$, and $o_{m,j}\in\{0,1\}$ indicates whether the image of modality $m$ can independently verify that value. For each sample and target modality $m$, we form the set of target-modality-invisible attributes for injection from the unified attribute set as

\begin{equation}
\mathcal H_m
=
\left\{
(j,a_j)\in\mathcal E
\;\middle|\;
\begin{aligned}
&o_{m,j}=0,\\
&\exists n\in\{R,N,T\}\setminus\{m\},\\
&o_{n,j}=1
\end{aligned}
\right\}.
\end{equation}

The attributes in $\mathcal H_m$ are invisible in the target modality but can be verified from the image of at least one other modality. We retain their unified values $a_j$ when injecting them, rather than predicting new values for the target modality. The intervention thus changes the correspondence between the added attributes and the target image without introducing cross-modal attribute-value conflicts.

For each sample and target modality $m$, we randomly shuffle the invisible attributes in $\mathcal H_m$ once and assign consecutive indices according to the shuffled order. For injection ratios $\eta=0$, $0.5$, and $1$, the selected subset $\mathcal H_m^{(\eta)}$ contains no attributes, the first 50\% of attributes by index, and all attributes, respectively. We add the selected subset to the original visible attribute set, giving

\begin{equation}
\mathcal E_m^{(\eta)}
=
\mathcal E_m
\cup\mathcal H_m^{(\eta)}.
\end{equation}

The same indexing is used for all three ratios, so the attributes selected at 50\% are also included at 100\%. We then keep the text generation model $G$ and modality prompt $P_m$ unchanged when generating a description from each attribute set as

\begin{equation}
D_m^{(\eta)}=G\!\left(\mathcal E_m^{(\eta)},P_m\right).
\end{equation}

The generation model still expresses only the attributes in its input set and preserves their unified values. We then use the three groups of descriptions to train CTRL separately and compare retrieval results under the same MSVR310 training and evaluation settings. In Table~\ref{tab:supp-intra-modal-consistency}, Mean attributes is the average number of input attributes per modality description, and Mean words is the average number of English words in the generated descriptions. Both statistics are computed over the full set of generated modality descriptions.

\begin{table}[htbp]
\centering
\caption{Effects of modality-invisible attribute injection on MSVR310 retrieval and descriptions.}
\label{tab:supp-intra-modal-consistency}
\small
\renewcommand{\arraystretch}{1.10}
\setlength{\tabcolsep}{2.5pt}
\begin{adjustbox}{max width=\linewidth}
\begin{tabular}{lcccc}
\toprule
\textbf{Attribute composition} & \textbf{mAP} & \textbf{R-1}
& \shortstack{Mean\\words} & \shortstack{Mean\\attributes} \\
\midrule
\rowcolor{black!7}
Visible attributes only (Ours) & \textbf{67.6} & \textbf{81.2} & 56.99 & 17.84 \\
Visible + 50\% invisible attributes & 66.9 & 79.2 & 64.70 & 20.80 \\
\addlinespace[3pt]
Visible + 100\% invisible attributes & 66.0 & 79.4 & 70.53 & 23.42 \\
\bottomrule
\end{tabular}
\end{adjustbox}
\end{table}

The three rows of Table~\ref{tab:supp-intra-modal-consistency} correspond to using only visible attributes, adding 50\% of the invisible attributes, and adding all invisible attributes, respectively. With visible attributes alone, each description contains an average of 17.84 attributes and 56.99 words, and CTRL achieves 67.6\% mAP and 81.2\% Rank-1 accuracy. Injecting 50\% of the invisible attributes increases the mean numbers of attributes and words to 20.80 and 64.70, while mAP and Rank-1 decrease to 66.9\% and 79.2\%. Injecting all invisible attributes further increases these means to 23.42 attributes and 70.53 words, while mAP decreases to 66.0\% and Rank-1 is 79.4\%. Although injecting more invisible attributes produces descriptions with more attributes and words, retrieval performance under both settings remains below the visible-only baseline, and mAP declines as the injection ratio increases. This indicates that injecting attributes invisible in the target modality weakens the consistency between its description and image and may lead to poorer retrieval performance, even when attribute values remain consistent across modalities.

\subsubsection{Effect of Cross-modal Attribute-Value Consistency}

\textbf{Experimental design.} To investigate the effect of cross-modal attribute-value consistency on retrieval performance, we repair the naturally occurring cross-modal attribute-value conflicts in the NEXT text while keeping the remaining description content unchanged. We choose NEXT because its text has the lowest sample-level consistency rate in Section~\ref{app:cross-consistency-eval}, where attribute-value conflicts are the most prevalent. The repair follows a majority-support rule. When two modalities of a sample assign the same value to an attribute and the third modality assigns a conflicting value, we correct the value of the third modality to the one jointly supported by the other two. Determining the corrected value from the majority judgment in the existing descriptions improves its reliability and limits the impact on intra-modal image-text consistency.

Following the notation above, let $m\in\{R,N,T\}$ index the RGB, NIR, and TIR modalities, and let $D_m^{\mathrm{NEXT}}$ denote the original NEXT description. For an attribute $j$ to which all three modalities assign a definite value, let $a_{m,j}$ denote its value in modality $m$, and let $\{m',m''\}=\{R,N,T\}\setminus\{m\}$ denote the other two modalities. The repaired value is

\begin{equation}
\widetilde a_{m,j}=
\begin{cases}
a_{m',j}, & a_{m',j}=a_{m'',j}\ne a_{m,j},\\
a_{m,j}, & \text{otherwise}.
\end{cases}
\end{equation}

Here, unequal values indicate an explicit semantic conflict on the same attribute, whereas values that may hold simultaneously, such as van and minivan, are not regarded as conflicting. No modification is made if the three modalities give mutually different values or if any modality does not give a definite value. The repair covers five attributes, namely brand, vehicle type, roof shape, roof rack presence, and spoiler presence. During the repair, only the words corresponding to the conflicting value are replaced, and all other content remains unchanged. For example, suppose the RGB, NIR, and TIR descriptions of a sample identify the vehicle brand as Volkswagen, Volkswagen, and Nissan, respectively. Since the RGB and NIR descriptions agree on the brand, we replace ``a white Nissan sedan'' with ``a white Volkswagen sedan'' in the TIR description. All other attributes in the TIR description and the full RGB and NIR descriptions remain unchanged. We denote the resulting descriptions by $\tilde{D}_m^{\mathrm{NEXT}}$.

\textbf{Experimental setup.} On MSVR310, we train and test CTRL with the original descriptions $D_m^{\mathrm{NEXT}}$ and the repaired descriptions $\widetilde D_m^{\mathrm{NEXT}}$, respectively. The two experiments use the same images, data splits, model architecture, and training settings, and both the training and test sets use the corresponding version of the descriptions.

\begin{table}[htbp]
\centering
\caption{Retrieval performance on MSVR310 before and after repairing the cross-modal attribute-value conflicts in the NEXT text.}
\label{tab:supp-cross-consistency-repair}
\small
\renewcommand{\arraystretch}{1.10}
\setlength{\tabcolsep}{3pt}
\begin{adjustbox}{max width=\linewidth}
\begin{tabular}{lcc}
\toprule
\textbf{Text} & \textbf{mAP} & \textbf{R-1} \\
\midrule
NEXT-Text & 62.1 & 75.5 \\
NEXT-Text + Conflict Repair & \textbf{63.5} & \textbf{76.1} \\
\bottomrule
\end{tabular}
\end{adjustbox}
\end{table}

\begin{figure*}[t]
\centering
\includegraphics[width=0.98\linewidth]{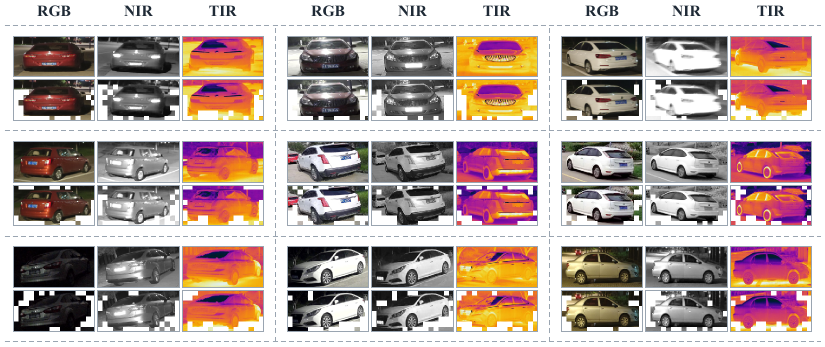}
\caption{Routing visualization of ITFR on MSVR310. Each region separated by dashed lines corresponds to one sample. For each displayed sample, the top row shows its RGB, NIR, and TIR input images, and the bottom row shows the corresponding routing results of ITFR. Patches in original colors denote the selected identity-discriminative patches, and white patches denote unselected patches.}
\label{fig:supp-itfr-routing}
 \vspace{-10pt}
\end{figure*}

\begin{figure*}[!t]
\centering
\captionsetup{type=figure}
\includegraphics[width=0.98\linewidth]{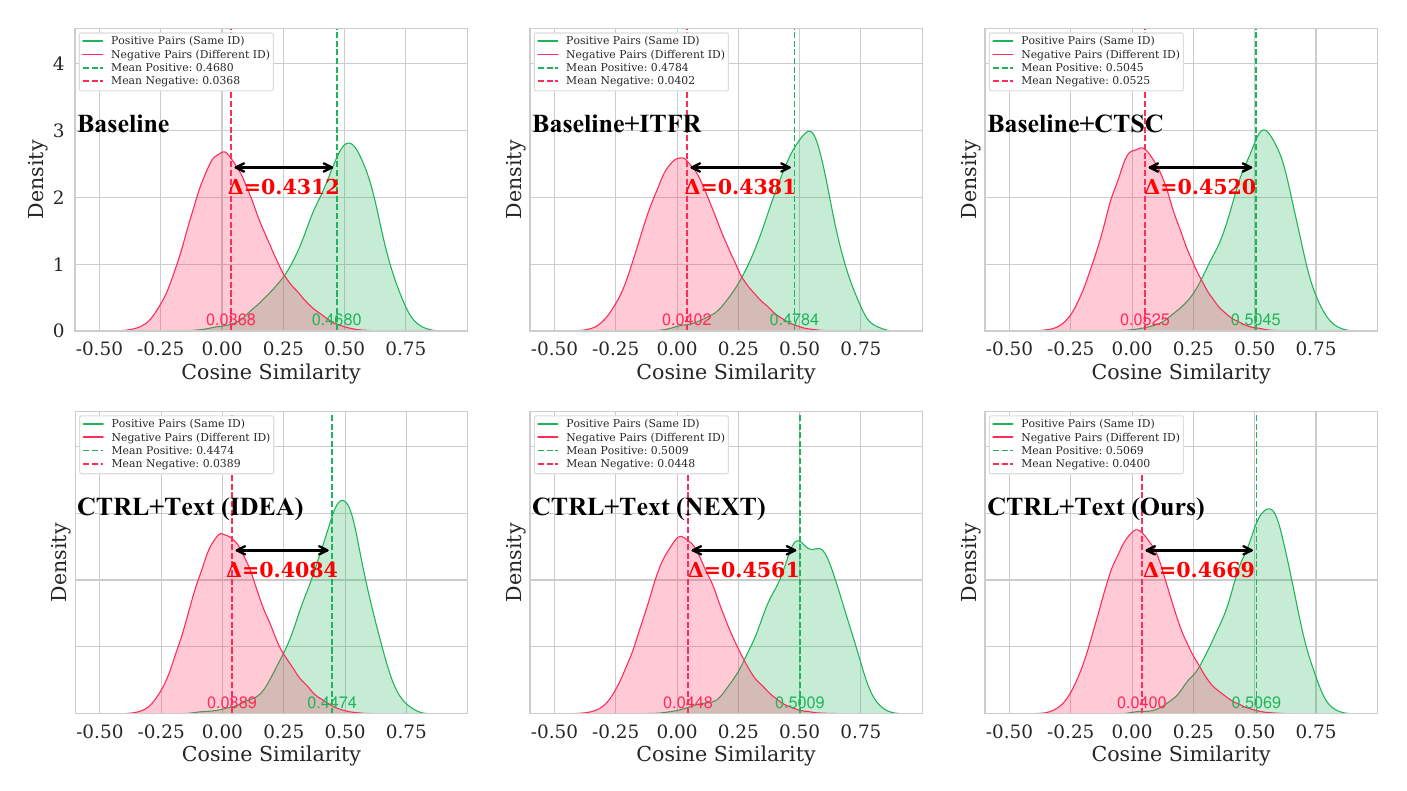}
 \vspace{-16pt}
\caption{Cosine-similarity distributions on MSVR310. The first row shows the baseline and the ITFR/CTSC ablations. The second row compares CTRL trained with IDEA-Text, NEXT-Text, and Ours-Text.}
\label{fig:supp-similarity-all}
 \vspace{-10pt}
\end{figure*}
\textbf{Results analysis.} As shown in Table~\ref{tab:supp-cross-consistency-repair}, after the cross-modal attribute-value conflicts are repaired, the mAP of CTRL increases from 62.1\% to 63.5\% and its Rank-1 accuracy increases from 75.5\% to 76.1\%, improvements of 1.4 and 0.6 points, respectively. Across the 2,087 triplets, we replaced 1,887 conflicting attribute values in the descriptions of 652 training samples and 716 test samples. The repair is limited to local edits to phrases expressing conflicting attribute values and leaves the attribute set, sentence structure, and remaining content of the descriptions unchanged. These results suggest that reducing cross-modal attribute-value conflicts can contribute to improved retrieval performance. Together with the results in Section~\ref{app:intra-consistency-effect}, these results show that both intra-modal image-text consistency and cross-modal attribute-value consistency affect retrieval performance, which supports our design of ensuring both types of consistency in the text generation pipeline.

\begin{figure*}[!t]
\centering
\captionsetup{type=figure}
\includegraphics[width=0.97\linewidth,trim=23 52 24 52,clip]{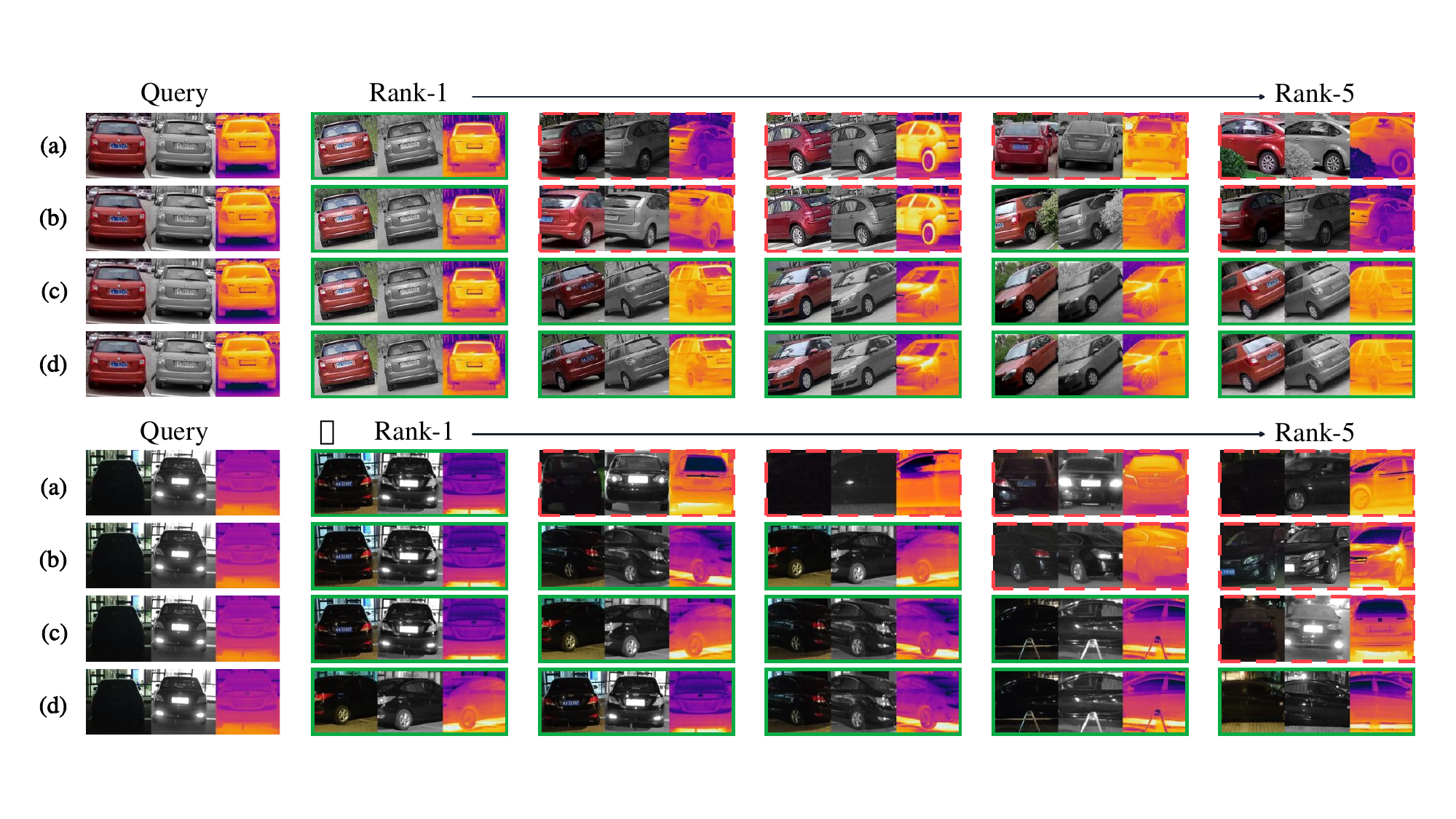}
\caption{Qualitative results of multimodal vehicle retrieval on MSVR310. For both daytime and nighttime queries, rows (a)--(d) correspond to the baseline, the baseline with ITFR, the baseline with CTSC, and the model with both modules, respectively. Green and red boxes indicate correct and incorrect matches, respectively.}
\label{fig:supp-retrieval-results}
 \vspace{-10pt}
\end{figure*}

\subsection{Visualization of ITFR Routing}

Figure~\ref{fig:supp-itfr-routing} presents the routing visualization of ITFR on MSVR310. For each sample, the top row shows its RGB, NIR, and TIR input images, and the bottom row shows the corresponding routing results of ITFR. Each input image is divided into 128 patches. We set the retention ratio $\kappa$ to 0.8, so 102 patches are assigned to the identity-discriminative set and kept in their original colors, while the remaining 26 are assigned to the weak-identity set and shown in white. Across different viewpoints and illumination conditions, the vehicle body regions in each modality are largely assigned to identity-discriminative patches, whereas background regions such as the ground and roadside are mainly assigned to weak-identity patches. This shows that, guided by textual semantics, ITFR effectively distinguishes identity-discriminative regions from background interference, thereby providing more reliable visual information for identity feature learning.

\subsection{Cosine similarity distribution visualization}

Figure~\ref{fig:supp-similarity-all} shows the cosine-similarity distributions of same-identity (positive) and different-identity (negative) pairs on MSVR310. Dashed lines mark the mean similarities, and $\Delta$ denotes their difference. In the first row, the baseline has a mean gap of 0.4312. Adding ITFR or CTSC individually increases it to 0.4381 and 0.4520, respectively, showing that each module improves the mean separation of positive and negative pairs. In the second row, CTRL is trained with different generated descriptions while its architecture remains fixed. IDEA-Text and NEXT-Text yield gaps of 0.4084 and 0.4561, whereas our text achieves the largest gap of 0.4669. Its positive-pair mean reaches 0.5069 while its negative-pair mean remains at 0.0400. Together, these comparisons show that the proposed modules and our descriptions both contribute to more distinguishable identity representations.

\subsection{Retrieval Results for Module Ablations}

Figure~\ref{fig:supp-retrieval-results} presents the top-5 retrieval results for daytime and nighttime queries on MSVR310. Row (a) shows the baseline. Row (b) adds ITFR alone, row (c) adds CTSC alone, and row (d) adds both modules. Green and red boxes indicate correct and incorrect matches. The baseline retrieves only one correct top-5 match for each query, while other high-ranked results include vehicles with similar appearances. ITFR alone raises the correct-match counts to two and three for the daytime and nighttime queries, respectively, whereas CTSC alone raises them to five and four. With both modules, all five results are correct for each query. These examples show the individual and combined improvements brought by ITFR and CTSC.

\begin{figure*}[tp]
\centering
\captionsetup{type=figure}
\includegraphics[width=\linewidth]{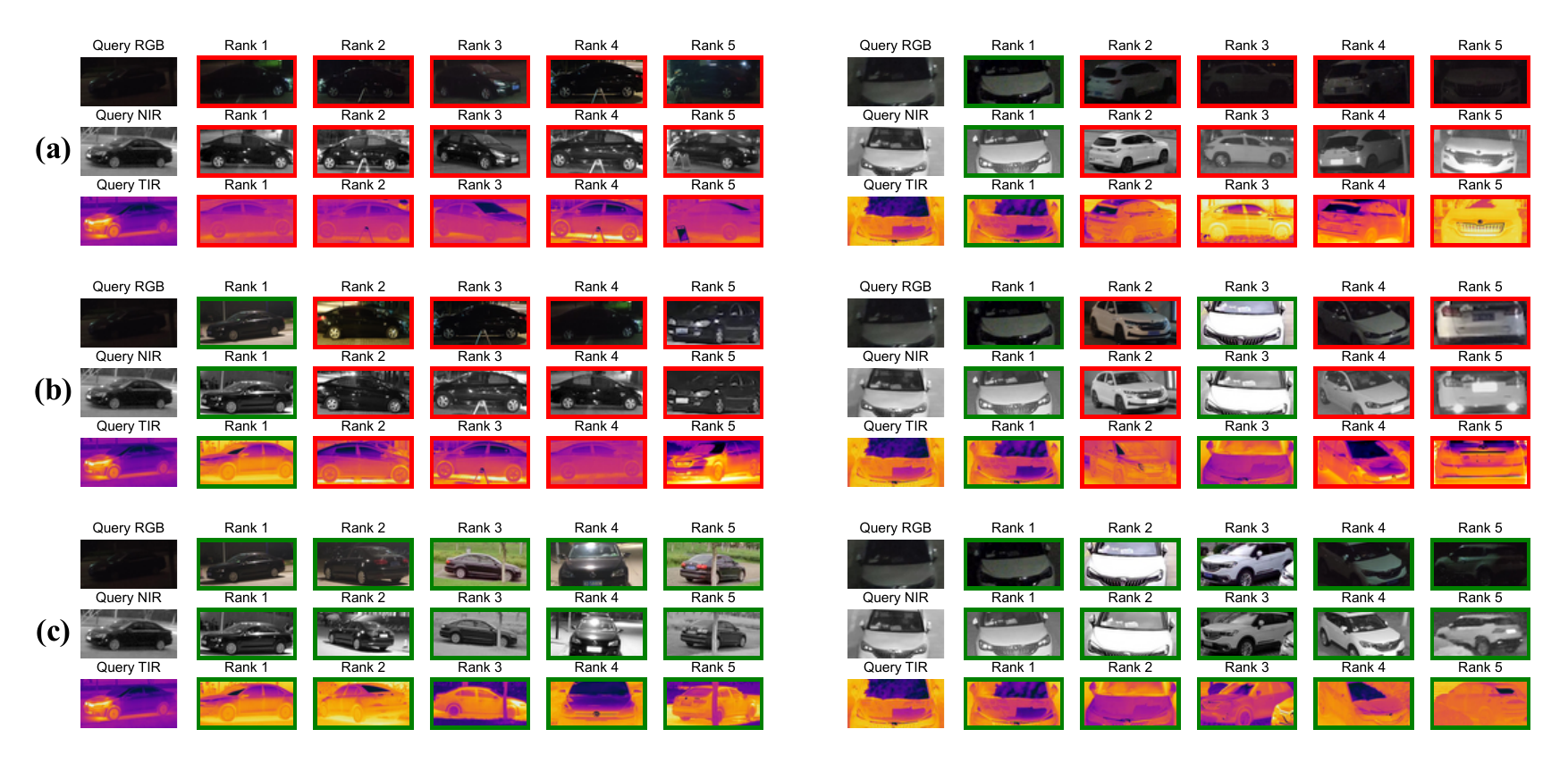}
\caption{Top-5 retrieval results of IDEA on MSVR310 using (a) IDEA-Text, (b) NEXT-Text, and (c) Ours-Text.}
\label{fig:supp-idea-three-texts-msvr310}
\par\medskip
\captionsetup{type=figure}
\includegraphics[width=\linewidth]{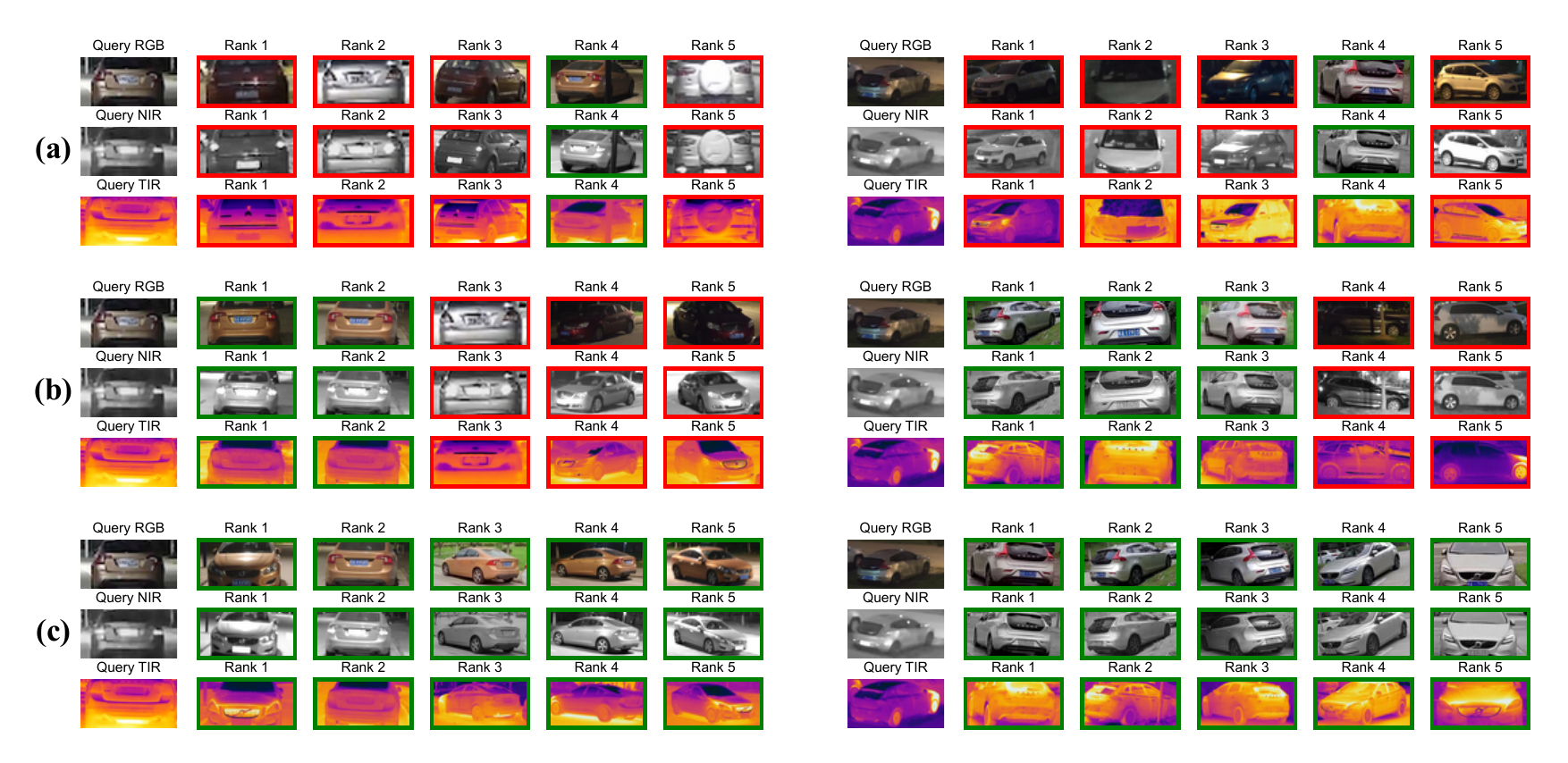}
\caption{Top-5 retrieval results of CTRL on MSVR310 using (a) IDEA-Text, (b) NEXT-Text, and (c) Ours-Text.}
\label{fig:supp-ctrl-three-texts-msvr310}
\end{figure*}

\subsection{Retrieval Results with Different Generated Texts}

Figures~\ref{fig:supp-idea-three-texts-msvr310} and~\ref{fig:supp-ctrl-three-texts-msvr310} compare the top-5 retrieval results of IDEA and CTRL using different generated texts. Within each model, all three settings use the same queries. Green and red boxes indicate correct and incorrect matches, respectively. IDEA-Text produces many mismatches for both models. NEXT-Text improves the results, but incorrect matches remain in the top five. With Ours-Text, both IDEA and CTRL retrieve five correct matches for every query shown. In these examples, Ours-Text helps both models distinguish target vehicles, yielding more accurate rankings.

\makeatletter
\setlength{\@dblfptop}{0pt}
\makeatother

\end{document}